\documentclass[11pt,letterpaper,onecolumn]{article}

\usepackage[letterpaper,margin=1in]{geometry}
\usepackage[T1]{fontenc}
\usepackage[utf8]{inputenc}
\usepackage{lmodern}
\usepackage{microtype}
\usepackage{mathtools,amssymb,amsthm}
\usepackage{booktabs,array}
\usepackage[hidelinks,pdfusetitle]{hyperref}
\usepackage[capitalise,nameinlink,noabbrev]{cleveref}

\renewenvironment{abstract}
  {\begin{center}\normalfont\normalsize\bfseries\abstractname\end{center}
   \begin{quotation}\normalfont\normalsize}
  {\end{quotation}}

\theoremstyle{plain}
\newtheorem{theorem}{Theorem}[section]
\newtheorem{lemma}[theorem]{Lemma}
\newtheorem{proposition}[theorem]{Proposition}

\theoremstyle{definition}
\newtheorem{definition}[theorem]{Definition}

\theoremstyle{remark}

\newcommand{\R}{\mathbb{R}}
\newcommand{\bits}{\{0,1\}}
\newcommand{\ind}[1]{\mathbf{1}\!\left\{#1\right\}}
\newcommand{\eps}{\varepsilon}
\newcommand{\cH}{\mathcal{H}}
\newcommand{\cE}{\mathcal{E}}
\newcommand{\cP}{\mathcal{P}}
\newcommand{\BM}{\operatorname{BM}}
\newcommand{\OptBM}{\operatorname{OptBM}}
\newcommand{\norm}[1]{\left\lVert#1\right\rVert}
\newcommand{\wh}{\widehat}
\newcommand{\wt}{\widetilde}
\newcommand{\hbin}{h_2}
\newcommand{\supp}{\operatorname{supp}}
\newcommand{\Bern}{\operatorname{Bernoulli}}
\title{Spatial Communication Complexity of Agnostic Halfspace Learning}
\author{Vera Yang\\Independent Researcher}

\date{}

\begin{document}

\hypersetup{pageanchor=false}
\begin{titlepage}
  \maketitle
  \thispagestyle{empty}
  \begin{abstract}
    We study the communication required for agnostic learning of homogeneous
halfspaces in $\R^D$ when each transmitted bit is charged by the distance
it travels. For each physical dimension $p$, we give feature
marginals on $\Theta(D)$ unit-separated terminals in $\R^p$ for which both
proper and improper learning have optimal worst-case expected cost
$\Theta(D^{1+1/p})$ bit-meters, over all conditional label distributions.
The bounds hold for any sufficiently small positive excess risk and
arbitrarily high confidence. The learner may choose the terminal positions,
network, and output location in advance; the lower bounds remain valid
when each terminal is given its exact conditional label probabilities.

We also exhibit a restricted family of conditional label distributions
with the same feature marginals for which proper learning still costs
$\Theta(D^{1+1/p})$ bit-meters, while improper learning requires no communication.

For arbitrary conditional labels, the optimal cost scales as
$\Theta(D^{3/2})$ in two physical dimensions and $\Theta(D^{4/3})$ in three,
an asymptotic improvement by a factor of $D^{1/6}$. This comparison highlights
the potential of three-dimensional placement for reducing information
movement in future spatial learning systems.

  \end{abstract}
\end{titlepage}
\hypersetup{pageanchor=true}

\pagenumbering{arabic}
\section{Introduction}
\label{sec:introduction}

\subsection{Problem and Results}
\label{sec:problem-results}
We study the communication needed to learn homogeneous halfspaces from
data held at spatially separated terminals. We consider the agnostic
setting: given $\eps>0$, the learner seeks a classifier with error
at most $\eps$ above the optimal halfspace error~\cite{KearnsSchapireSellie1994}.
We compare \emph{proper} learners, which must return a halfspace, with \emph{improper}
learners, which may return any binary classifier meeting the same error
guarantee. This restriction can increase communication
\cite{BalcanBlumFineMansour2012,KaneLivniMoranYehudayoff2019}.

Advances in three-dimensional integration and advanced packaging aim to bring
memory and computation closer together, reducing the distance and energy cost
of data movement. These developments motivate studying how much the
communication required for learning can change when data terminals are
allowed to occupy a three-dimensional volume rather than a plane. We consider
this idealized design freedom without imposing the physical constraints of a
particular hardware architecture.

Counting bits alone ignores how far they travel.
We use Grover's bit-meter measure~\cite{Grover2015}, charging each
transmitted bit by its link length. This choice is motivated by communication energy
in circuits; spatial dataflow models likewise account for message
distance~\cite{GianinazziEtAl2025}. We leave local computation and sampling
uncharged to isolate communication cost. We ask how the optimal bit-meter
cost depends on feature dimension and whether requiring a halfspace
increases this cost.

Let positive integers $D$ and $p$ denote the feature dimension and physical dimension,
respectively. We treat $p$ as fixed in asymptotic bounds.
Our comparison class is the set of homogeneous halfspaces
\begin{equation}
 \cH_D=\{h_w:x\mapsto\ind{\langle w,x\rangle>0}:w\in\R^D\},
 \label{eq:halfspaces}
\end{equation}
where $\ind{\cdot}$ denotes the indicator function. Let $P$ be a probability
distribution on $\R^D\times\bits$, and let $(X,Y)\sim P$ denote a feature
vector and its binary label. For a measurable classifier
$h:\R^D\to\bits$, let $R_P(h)=\Pr[h(X)\ne Y]$ denote its classification
risk and let $R_P^*(\cH_D)=\inf_{g\in\cH_D}R_P(g)$ denote the optimal
halfspace risk. The excess risk of $h$ is $R_P(h)-R_P^*(\cH_D)$.
For $\eps,\delta\in(0,1)$, the output $\wh h$ must satisfy
$R_P(\wh h)\le R_P^*(\cH_D)+\eps$ with probability at least $1-\delta$
over samples and learner randomness.

Let $U$ be a set of $n$ terminals. Terminal $u$ receives i.i.d. examples
from a local distribution $P_u$ on $\R^D\times\bits$, independently
across terminals. We evaluate classifiers on the equal mixture
$P=\frac{1}{n}\sum_{u\in U}P_u$. To focus on communication about labels,
we give every participant the entire tuple $\mu=(\mu_u)_{u\in U}$ in advance,
where $\mu_u$ is the feature marginal of $P_u$.
These marginals may differ across terminals. Let $\cE(\mu)$ denote the
family of all tuples $\mathbf P=(P_u)_{u\in U}$ with these marginals and
arbitrary conditional label distributions. We allow the learner to choose
terminal positions in $\R^p$ at pairwise distances at least one, a
communication network, and an output vertex, called the root, at which
the complete classifier must be evaluable without further communication.

Let $\mathcal F\subseteq\cE(\mu)$ be a nonempty family known in advance
to every participant, and let
$\OptBM^{\rm prop}_p(\cH_D,\mathcal F,\eps,\delta)$ denote the infimum
worst-case expected bit-meter cost of properly learning $\cH_D$ in
physical dimension $p$, with excess risk at most $\eps$ and success
probability at least $1-\delta$ for every $\mathbf P\in\mathcal F$.
Similarly, let
$\OptBM^{\rm imp}_p(\cH_D,\mathcal F,\eps,\delta)$ denote the infimum
when the output may be any measurable binary classifier, with the same
excess-risk benchmark $R_P^*(\cH_D)$. Section~\ref{sec:model} defines
the admissible networks, protocols, and their costs.

\begin{theorem}[Proper and improper learning on the paired midpoint family]
\label{thm:main}
There is an absolute constant $\eps_*>0$ and, for every integer $D\ge2$,
a marginal tuple $\mu_D$ on $n=2\lfloor D/2\rfloor$ terminals and
a family $\mathcal M_D\subseteq\cE(\mu_D)$, both independent of $p$,
with the following property. For each integer $p\ge1$ there exists an integer
$D_0(p)\ge2$ such that, for all $D\ge D_0(p)$ and uniformly
for $0<\eps\le\eps_*$ and $0<\delta\le1/3$,
\begin{equation}
 \OptBM^{\rm prop}_p(\cH_D,\mathcal M_D,\eps,\delta)
 =\Theta(D^{1+1/p}).
 \label{eq:main-law}
\end{equation}
The proper lower bound also holds with exact local conditional label
probabilities as inputs. In the improper case, for every $D\ge2$ and
$\eps,\delta\in(0,1)$,
\[
 \OptBM^{\rm imp}_p(\cH_D,\mathcal M_D,\eps,\delta)=0.
\]
\end{theorem}

A fixed conjunction $c_D$ of two homogeneous halfspaces establishes
the improper bound. For every $\mathbf P\in\mathcal M_D$, its mixture $P$
satisfies $R_P(c_D)=1/32\le R_P^*(\cH_D)\le3/64$.
In physical dimensions $p=2$ and $p=3$, the proper costs are $\Theta(D^{3/2})$ and
$\Theta(D^{4/3})$, respectively, with wire crossings allowed in both cases.

The rate in \Cref{thm:main} relies on the feature dimension growing with
the number of terminals. As we show in \Cref{app:fixed-dimension-proof},
for fixed feature dimension and constant accuracy and confidence, proper
learning is possible at cost $O(n^{1/p})$ for arbitrary marginal
tuples in any fixed physical dimension $p$.

We allow arbitrary conditional label distributions and give the following
result for the same feature marginals.

\begin{theorem}[Arbitrary conditional labels]\label{thm:full-environment}
For the marginal tuples $\mu_D$ and constant $\eps_*$ above, every fixed
integer $p\ge1$ and fixed $\eps\in(0,\eps_*]$ satisfy
\begin{align}
 \OptBM^{\rm prop}_p(\cH_D,\cE(\mu_D),\eps,\delta)
 &=\Theta(D^{1+1/p}),\label{eq:full-environment-proper}\\
 \OptBM^{\rm imp}_p(\cH_D,\cE(\mu_D),\eps,\delta)
 &=\Theta(D^{1+1/p})\label{eq:full-environment-improper}
\end{align}
for all sufficiently large $D$, uniformly for $0<\delta\le1/3$.
A proper learner achieves the upper bound using
$O(\log(D/\delta)/\eps^2)$ samples per terminal.
\end{theorem}

We obtain the improper lower bound with the same feature marginals $\mu_D$ and
a different choice of conditional label distributions. The proof is given in
\Cref{app:improper-full}.

\subsection{Proof Overview}
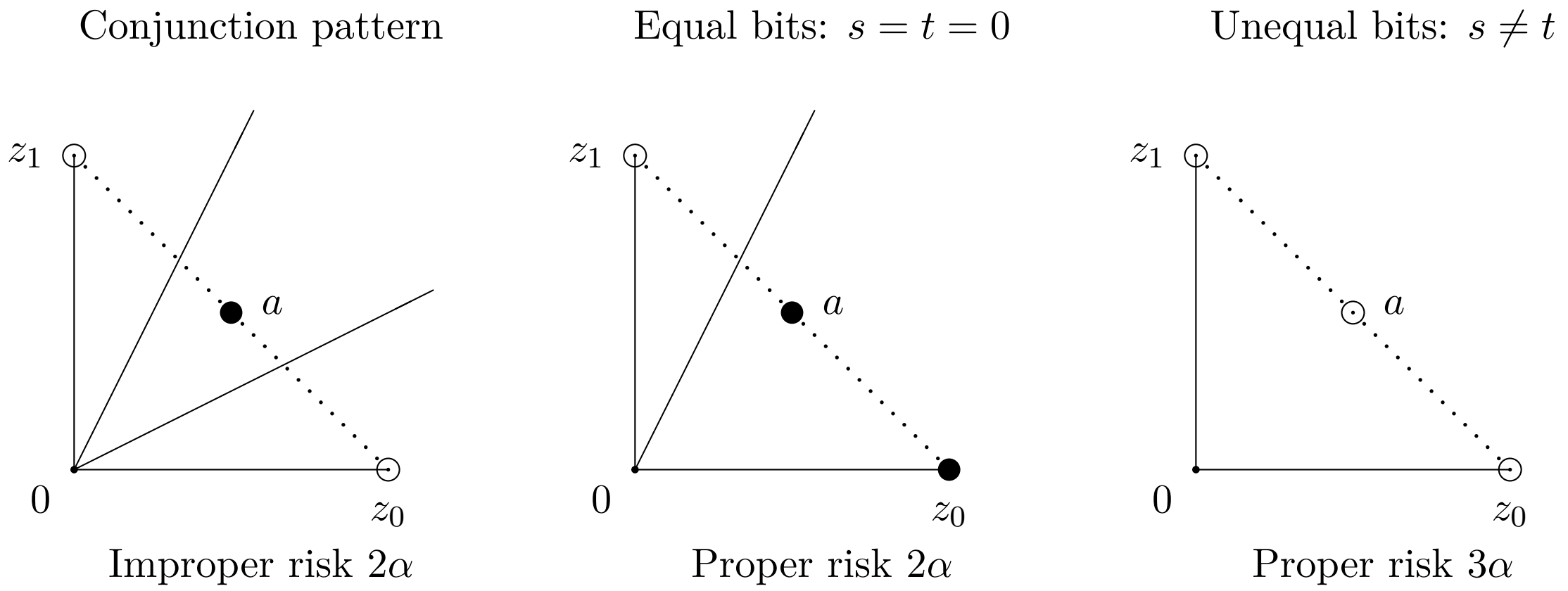
\begin{figure}[htbp]
\centering
\setlength{\unitlength}{1pt}
\begin{picture}(450,151)
  \put(0,0){\begin{picture}(150,151)
    \put(75,143){\makebox(0,0){Conjunction pattern}}
    \put(25,25){\line(1,0){84}}
    \put(25,25){\line(0,1){84}}
    \multiput(25,109)(3,-3){29}{\circle*{0.6}}
    \thinlines
    \put(25,25){\line(2,1){96}}
    \put(25,25){\line(1,2){48}}
    \put(25,25){\circle*{2}}
    \put(109,25){\circle{6}}
    \put(25,109){\circle{6}}
    \put(67,67){\circle*{6}}
    \put(16,17){\makebox(0,0){$0$}}
    \put(109,13){\makebox(0,0){$z_0$}}
    \put(12,109){\makebox(0,0){$z_1$}}
    \put(78,69){\makebox(0,0){$a$}}
    \put(75,-1){\makebox(0,0){Improper risk $2\alpha$}}
  \end{picture}}
  \put(150,0){\begin{picture}(150,151)
    \put(75,143){\makebox(0,0){Equal bits: $s=t=0$}}
    \put(25,25){\line(1,0){84}}
    \put(25,25){\line(0,1){84}}
    \multiput(25,109)(3,-3){29}{\circle*{0.6}}
    \thinlines
    \put(25,25){\line(1,2){48}}
    \put(25,25){\circle*{2}}
    \put(109,25){\circle*{6}}
    \put(25,109){\circle{6}}
    \put(67,67){\circle*{6}}
    \put(16,17){\makebox(0,0){$0$}}
    \put(109,13){\makebox(0,0){$z_0$}}
    \put(12,109){\makebox(0,0){$z_1$}}
    \put(78,69){\makebox(0,0){$a$}}
    \put(75,-1){\makebox(0,0){Proper risk $2\alpha$}}
  \end{picture}}
  \put(300,0){\begin{picture}(150,151)
    \put(75,143){\makebox(0,0){Unequal bits: $s\ne t$}}
    \put(25,25){\line(1,0){84}}
    \put(25,25){\line(0,1){84}}
    \multiput(25,109)(3,-3){29}{\circle*{0.6}}
    \put(25,25){\circle*{2}}
    \put(109,25){\circle{6}}
    \put(25,109){\circle{6}}
    \put(67,67){\circle{6}}
    \put(16,17){\makebox(0,0){$0$}}
    \put(109,13){\makebox(0,0){$z_0$}}
    \put(12,109){\makebox(0,0){$z_1$}}
    \put(78,69){\makebox(0,0){$a$}}
    \put(75,-1){\makebox(0,0){Proper risk $3\alpha$}}
  \end{picture}}
\end{picture}
\caption{The midpoint switch in feature space. Filled and open circles
at the three nonzero support points denote predictions one and zero, respectively.
The left panel shows the conjunction that contains $a$ and excludes $z_0,z_1$.
When the bits agree, a proper classifier can include the endpoint with
positive-label probability $1/2$ at no additional risk (middle).
When they disagree, excluding $a$ is
cheaper than including either endpoint (right).
For $s=t=1$, interchange the endpoint names in the middle panel.}
\label{fig:midpoint-switch}
\end{figure}

We begin the lower-bound construction with a pair of terminals and three
nonzero feature points. Let $z_0,z_1\in\R^D$ be orthogonal unit vectors and let
$a=(z_0+z_1)/2$ be their midpoint.
A halfspace cannot realize the prediction pattern that labels $a$ one and
both endpoints zero, as shown in the left panel of \Cref{fig:midpoint-switch}.
With deterministic labels in this forbidden pattern, a learner could
choose in advance which prediction to sacrifice. We make the less
costly choice depend on two bits, one held privately by each terminal.

Denote these bits by $s,t\in\{0,1\}$. Each terminal assigns mass $\alpha$ at the
positively labeled midpoint and $4\alpha$ at each endpoint, for a
fixed sufficiently small $\alpha>0$; the remaining mass is at a
negatively labeled origin. For a terminal with bit $s$, the conditional label at
$z_s$ is uniform on $\{0,1\}$, while the label at $z_{1-s}$ is zero.
Let $Q_s$ be the local distribution determined by bit $s$.

The population distribution of the pair is the equal mixture
$Q_{s,t}=(Q_s+Q_t)/2$. When $s=t$, the conditional probability of label one
at $z_s$ is $1/2$. Predicting one at $z_s$ costs no extra
risk and allows a halfspace to include the
midpoint, attaining risk $2\alpha$. For unequal bits, both endpoints
have positive-label probability $1/4$. Including either costs an extra
$2\alpha$, whereas excluding the midpoint costs only $\alpha$.
The all-negative pattern is then optimal, with risk $3\alpha$.
In particular, every halfspace $h$ satisfies
\[
 R_{Q_{s,t}}(h)-R^*_{Q_{s,t}}(\cH_D)
 \ge\alpha\ind{h(a)\ne\ind{s=t}}.
\]
Figure~\ref{fig:midpoint-switch} shows these alternatives.

We now replicate this two-terminal construction on $q=\lfloor D/2\rfloor$
disjoint coordinate pairs. For each $e\in\{1,\ldots,q\}$, let $a_e$
denote the midpoint in pair $e$ and $\sigma_{(e,0)},\sigma_{(e,1)}$ the bits
held by its two terminals. Let $\sigma$ be the vector of all $2q$ bits and
$P^\sigma$ be the equal mixture of the $2q$ local distributions.
Because each pair occupies a separate pair of coordinates, concatenating
coefficient vectors of the optimal halfspaces gives a halfspace attaining all local
optima.

Averaging the preceding inequality over the pairs gives, for every
$h\in\cH_D$,
\[
 R_{P^\sigma}(h)-R^*_{P^\sigma}(\cH_D)
 \ge\frac\alpha q\sum_{e=1}^q
 \ind{h(a_e)\ne\ind{\sigma_{(e,0)}=\sigma_{(e,1)}}}.
\]
Thus any halfspace with excess risk at most $\eps$ recovers the equality
bits from its midpoint predictions with at most $q\eps/\alpha$ errors.

To lower-bound the bit-meter cost of this recovery, draw independent
uniform terminal bits. The open radius-$1/2$ balls around terminals are
disjoint since terminals are unit-separated. Since a ball of radius $t$
contains at most $(2t+1)^p$ terminals, for $q\ge2^p$ and
$0<t\le q^{1/p}/4$, at most $q$ of
the $2q$ terminals lie inside the ball centered at the root, leaving at
least $q/2$ pairs with a terminal outside. The equality bits of pairs with
a terminal outside the ball remain independent and uniform after the inside
inputs are revealed.
For $\eps\le\alpha/8$, the learner recovers these bits with at most $q/8$
errors with probability at least $2/3$. Fano's inequality therefore implies
that $\Omega(q)$ bits of information must cross the boundary in expectation.
Integrating over $0<t\le q^{1/p}/4$ gives $\Omega(D^{1+1/p})$ bit-meters.

For the upper bound, if we place the terminals on a unit grid and connect
them directly to a root, then on $\mathcal M_D$ the two terminals in pair
$e$ only have to send estimates of their bits $\sigma_{(e,0)}$ and
$\sigma_{(e,1)}$. For arbitrary conditional labels, each terminal instead
estimates its conditional label probabilities at the three nonzero support
points, quantizes each estimate to a finite set of levels, and sends them to the root.
The root selects a feasible pattern minimizing the estimated risk for each
terminal pair and concatenates the corresponding coefficient vectors to
obtain a halfspace. For fixed $\eps$, each terminal sends $O(1)$ bits, and
the total root-to-terminal distance is $O(D^{1+1/p})$, giving the matching
communication upper bound.

\subsection{Relation to Prior Work}
\label{sec:prior-work}

The physical cost of computation has been studied through models that
account for circuit geometry, running time, and the distance over which
information travels. Grover, Goldsmith, and Sahai~\cite{GroverGoldsmithSahai2012} derive lower
bounds on encoding and decoding energy using a model that charges the
product of wiring area and clock cycles.
Blake and Kschischang~\cite{BlakeKschischang2015} also use an area--time
cost, taking the product of circuit area and clock cycles to derive energy
lower bounds for decoders over the binary erasure channel.
To account directly for the distance traveled by
information, the bit-meter communication cost used here was proposed by
Grover~\cite{Grover2015} as an energy measure in his information-friction
model. Distance also enters the wireless-network analysis of Gupta and
Kumar~\cite{GuptaKumar2000}, who weight delivered traffic by source--destination
distance and measure transport capacity in bit-meters per second.
The information-friction perspective also leads to limits on the
energy required for computation~\cite{VyavahareMahzoonGroverLimayeManjunath2014}.
Using bit-meter cost, Blake and Kschischang~\cite{BlakeKschischang2019}
prove a lower bound for three-dimensional decoding circuits and describe
its extension to arbitrary physical dimension in a remark. For positive-rate
codes of block length $N$ with exponentially small block error probability
over a binary erasure channel, they show that decoding requires
$\Omega(N^{1+1/p})$ bit-meters in any fixed physical dimension $p$.
Here we ask how learning to a required accuracy forces information to move.

The available network paths also determine how information can reach the
output vertex, and network communication complexity studies how these
constraints affect the cost of computing a function.
Tiwari developed lower bounds by reducing network computation to
communication on linear arrays~\cite{Tiwari1987}.
\cite{ChattopadhyayRadhakrishnanRudra2014,ChattopadhyayRudra2015} obtain bounds that
depend on geometric and topological parameters such as the minimum sum of
shortest-path distances from the input vertices to a gathering point and
the size of a minimum Steiner tree connecting those vertices. These results
show how the cost of transporting information through a network depends on
whether partial answers can be combined along a tree.
Our lower bound similarly captures the cost of transporting information
through a spatially embedded network, but in a learning setting rather than
a fixed distributed computation.

In the distributed learning setting, prior work has studied how
communication and interaction affect the cost of classification.
\cite{DaumePhillipsSahaVenkatasubramanian2012,DaumePhillipsSahaVenkatasubramanian2012ALT}
use interaction, selected examples, and multiplicative weight updates to
reduce communication for classification on noiseless finite datasets.
Properness can be costly in two-party parity learning, where
\cite{BalcanBlumFineMansour2012} establish a
communication separation between proper and improper learners.
For proper learning more generally,
\cite{KaneLivniMoranYehudayoff2019} relate the communication
requirements to realizability testing and convex-hull intersection,
measuring communication in examples and bits. For learning halfspaces,
\cite{BravermanKolMoranSaxena2021}
obtain nearly optimal two-party bit bounds for exact realizable learning
on a known finite domain, using an improper learner.
Beyond communication, proper-improper separations also arise from computational
restrictions~\cite{PittValiant1988}, adversarial
robustness~\cite{MontasserHannekeSrebro2019}, and multiclass sample
complexity~\cite{DanielyShalevShwartz2014}.
Our separation concerns distance-weighted communication at constant
excess risk, with the complete output at the root.

Learning with a fixed feature distribution provides a framework for
studying how distributional knowledge affects
learnability~\cite{BenedekItai1991}.
With a known feature marginal,
\cite{AsilisDevicDughmiSharanTeng2025} give randomized proper
learners with near-optimal expected error for
realizable problems on finite domains. For the classical realizable PAC
model, however, they show limitations of proper learnability, including
in multiclass settings.
In addition to classification, communication constraints are studied in
distributed statistical estimation, where machines hold finite samples
from a common unknown
distribution~\cite{ZhangDuchiJordanWainwright2013,GargMaNguyen2014,BravermanGargMaNguyenWoodruff2016}.
We study the agnostic setting with a fixed tuple of local feature marginals
and arbitrary conditional labels. For our lower bound, we give
each terminal access to its exact conditional label probabilities without
requiring local estimation from samples. We use this stronger input model
to isolate the communication needed to select a competitive halfspace
at the root.

\section{Model}
\label{sec:model}

We now formalize learning over a spatially embedded network.
We first specify the statistical environment, then define the communication
model and optimal learning cost, and finally relate transcript entropy to
communication across a cut.

\subsection{Statistical Environment}
We work with the homogeneous halfspace class $\cH_D$ defined in
\eqref{eq:halfspaces} and use the risk notation introduced in
\Cref{sec:problem-results}.
A proper learner outputs a member of $\cH_D$ on every execution.
An improper learner may output any measurable binary classifier, with the
same optimal-halfspace risk $R_P^*(\cH_D)$ as its benchmark.

Let $U$ be a set of $n$ terminals. Each terminal $u\in U$ has access to
i.i.d. examples from a local distribution $P_u$ on $\R^D\times\bits$,
with samples independent across terminals. We evaluate classifiers on the
equal mixture $P=\frac1n\sum_{u\in U}P_u$.
The entire tuple of feature marginals $\mu=(\mu_u)_{u\in U}$ is known
in advance to every participant. For this tuple, define the
\emph{fixed-marginal environment}
\begin{equation}
 \cE(\mu)=\{\mathbf P=(P_u)_{u\in U}:P_{u,X}=\mu_u\text{ for all }u\in U\}.
 \label{eq:environment}
\end{equation}
Here $P_{u,X}$ denotes the feature marginal of $P_u$.
Thus $\cE(\mu)$ fixes the feature marginals while leaving the conditional
label distributions unrestricted.

\subsection{Communication Model}
To charge each transmitted bit for the distance it travels, we specify
both the network and its placement in physical space.
\begin{definition}[Communication substrate]\label{def:substrate}
A $p$-dimensional substrate consists of a finite connected undirected graph $G=(\mathcal V,E_G)$,
an injection $\iota:U\hookrightarrow\mathcal V$, an output vertex $r_\star\in\mathcal V$ called the
root, a placement $\phi:\mathcal V\to\R^p$, and positive link lengths $\ell_f$, with
\begin{equation}
 \ell_{xy}\ge\norm{\phi(x)-\phi(y)}_2\quad(xy\in E_G),\qquad
 \norm{\phi(\iota(u))-\phi(\iota(v))}_2\ge1\quad(u\ne v).
 \label{eq:substrate}
\end{equation}
Vertices outside $\iota(U)$ initially have no local input.
Auxiliary vertices may be placed arbitrarily and need not be separated,
and wires may cross.
\end{definition}
To isolate distance-weighted communication, we impose no bandwidth or
wire-area constraints and leave local computation, sampling, and randomness
uncharged. The assumption of unit separation fixes the spatial scale,
since choosing any other minimum separation $c>0$ multiplies all optimal
costs by $c$. A similar geometric assumption is used by
Vit\'anyi~\cite{Vitanyi1988}, who bounds interconnect length for unit-volume
vertices while allowing wires of zero volume.

We consider binary interactive communication protocols. Let $R$ denote all
shared and private random tapes used for communication and local computation,
independent of the inputs, and let $T_f$ be the completed binary transcript
on edge $f$, including any control information
used by the protocol. We impose two requirements on the protocol to formalize
the information available across a network cut.

\begin{definition}[Legal protocol]\label{def:complete-transcript}
A protocol is legal if it terminates almost surely and satisfies the following
two properties:
\begin{enumerate}
\renewcommand{\labelenumi}{(\roman{enumi})}
\item For every fixed realization of $R$, the possible completed strings $T_f$ form
a prefix-free set for every edge $f$.
\item For every $\mathcal W\subseteq\mathcal V$, the initial
inputs on $\mathcal W$, the tapes $R$, and the crossing transcripts
$(T_f)_{f\in\partial_G\mathcal W}$ determine the final states on $\mathcal W$,
where $\partial_G\mathcal W$ is the edge boundary of $\mathcal W$.
\end{enumerate}
\end{definition}

The second property, which we refer to as \emph{cut replay}, allows either
side of a cut to be treated as one party.
In our upper bound construction, we use communication protocols with
schedules known in advance and fixed-length messages, which satisfy both
requirements.

\begin{definition}[Bit-meter complexity]\label{def:bm}
For a legal protocol $\Pi$ on a substrate $G$, define
\begin{equation}
 \BM_G(\Pi;\mathbf P)=\sum_{f\in E_G}\ell_f\,\mathbb E_{\mathbf P,\Pi}|T_f|.
 \label{eq:bm}
\end{equation}
The expectation is taken over the samples and protocol randomness.
We drop $\mathbf P$ when the input distributions are specified.
\end{definition}

\begin{definition}[Optimal learning cost]\label{def:optbm}
For a nonempty family $\mathcal F\subseteq\cE(\mu)$, positive integers
$p,D$, and $\eps,\delta\in(0,1)$, let
\begin{equation}
 \OptBM^{\rm prop}_{p}(\cH_D,\mathcal F,\eps,\delta)
 =\inf_{G,\Pi}\ \sup_{\mathbf P\in\mathcal F}\BM_G(\Pi;\mathbf P),
 \label{eq:optbm}
\end{equation}
where the infimum ranges over substrates $G$ and legal communication
protocols $\Pi$, and the learner must output a locally evaluable proper
hypothesis $\wh h$ at the root satisfying
\begin{equation}
 \Pr[R_P(\wh h)\le R_P^*(\cH_D)+\eps]\ge1-\delta
 \qquad(\mathbf P\in\mathcal F).
 \label{eq:success}
\end{equation}
Here, local evaluability allows the hypothesis to be evaluated at the root
on any feature vector using only the root's final state and local randomness, without
further communication. Let $\OptBM^{\rm imp}_{p}(\cH_D,\mathcal F,\eps,\delta)$
denote the improper learning cost, defined as above with the learner
allowed to output any measurable binary classifier.
\end{definition}

We also consider the \emph{exact-kernel model}. For finite-support marginals,
terminal $u$ is given the exact conditional probabilities
$\eta_{u,x}=P_u(Y=1\mid X=x)$ for every $x\in\supp(\mu_u)$ as its local input.
All other aspects of the communication model remain unchanged.

\begin{lemma}[Simulation from exact kernels]\label{lem:exact-kernel}
Every sample-based learner with finite-support feature marginals can be simulated
in the exact-kernel model with the same joint distribution of transcripts and outputs.
\end{lemma}
\noindent\emph{Proof.} See \Cref{app:exact-kernel-proof}.

\subsection{Transcript Entropy}
We next relate the information carried by transcripts across a cut to the
expected number of bits transmitted.
\Cref{lem:transcript-information} uses the fact that the entropy of a random
codeword from a prefix-free binary code is at most its expected
length~\cite{Shannon1948,McMillan1956}.
In \cref{sec:rooted-transport}, we combine this bound with Fano's
inequality~\cite{HoVerdu2010} to lower-bound the communication required
for approximate reconstruction.
Let $H$ and $I$ denote Shannon entropy and mutual information, respectively,
measured in bits, and let $\hbin(t)=-t\log t-(1-t)\log(1-t)$ denote binary entropy.

\begin{lemma}[Transcript entropy]
\label{lem:transcript-information}
Let $\mathcal W\subseteq\mathcal V$, $T_{\partial\mathcal W}=(T_f)_{f\in\partial_G\mathcal W}$, and
$C_{\mathcal W}=\sum_{f\in\partial_G\mathcal W}\mathbb E|T_f|$.
For any legal protocol and arbitrary random variables $\Xi,\Psi$,
\[
 I(\Psi;T_{\partial\mathcal W}\mid\Xi,R)\le C_{\mathcal W}.
\]
\end{lemma}
\begin{proof}
Conditional entropy and subadditivity give
\[
 I(\Psi;T_{\partial\mathcal W}\mid\Xi,R)
 \le H(T_{\partial\mathcal W}\mid\Xi,R)
 \le H(T_{\partial\mathcal W}\mid R)
 \le\sum_{f\in\partial_G\mathcal W}H(T_f\mid R).
\]
For each fixed $R=\omega$, the possible strings $T_f$ form a prefix-free code.
By the entropy bound for prefix-free codes~\cite{Shannon1948,McMillan1956},
$H(T_f\mid R=\omega)\le\mathbb E[|T_f|\mid R=\omega]$.
Averaging over $R$ and summing over
$f\in\partial_G\mathcal W$ proves the lemma.
\end{proof}

\section{The Midpoint Construction}
\label{sec:switch-compiler}

We now introduce the geometric construction underlying our main lower bounds.
We first construct a two-dimensional distribution in which the optimal
halfspace prediction at the midpoint encodes whether two input bits are equal,
while an incorrect prediction incurs excess risk. We then replicate the
construction on disjoint coordinate pairs.

\subsection{The Midpoint Switch}
Let $z_0,z_1\in\R^2$ be orthogonal unit vectors, and let $a=(z_0+z_1)/2$
be their midpoint. Set
\begin{equation}
 \alpha=\frac1{64},\qquad \rho=4\alpha=\frac1{16},\qquad
 \zeta=1-\alpha-2\rho=\frac{55}{64}.
 \label{eq:switch-masses}
\end{equation}
These choices give optimal halfspace risk at most $3/64$.
For $s\in\bits$, let the distribution $Q_s$ have feature masses
$(\zeta,\alpha,\rho,\rho)$ at $(0,a,z_0,z_1)$, with conditional label probabilities
\begin{equation}
 \eta_0=0,\qquad \eta_a=1,\qquad \eta_{z_s}=\tfrac12,
 \qquad \eta_{z_{1-s}}=0.
 \label{eq:switch-labels}
\end{equation}
For two bits $s,t$, let $Q_{s,t}=(Q_s+Q_t)/2$ and
$Z(s,t)=\ind{s=t}$. We call the family $(Q_{s,t})_{s,t\in\bits}$ the
\emph{midpoint switch}. Geometrically, $\{a\}$ and $\{z_0,z_1\}$ form a
Radon partition~\cite{Radon1921}, as illustrated in
\cref{fig:midpoint-switch}.

For a homogeneous halfspace $h$, let
$(A,B_0,B_1)=(h(a),h(z_0),h(z_1))$.
The feasible restrictions of homogeneous halfspaces to $(a,z_0,z_1)$ are
\[
 \cP=\{000,110,010,101,001,111\}.
\]
Each of these patterns is realized by some weight vector $(w_0,w_1)$
in the basis $(z_0,z_1)$. The remaining patterns are impossible:
$100$ would require $w_0,w_1\le0$ and $w_0+w_1>0$, while $011$ would
require $w_0,w_1>0$ and $w_0+w_1\le0$.
In particular, every feasible pattern satisfies
\begin{equation}
 A\le B_0+B_1.
 \label{eq:radon-implication}
\end{equation}

\Cref{lem:switch-risks} states that a midpoint prediction inconsistent with
$Z(s,t)$ incurs at least $\alpha$ excess risk.

\begin{lemma}[Midpoint prediction and excess risk]\label{lem:switch-risks}
\label{lem:switch-penalty}
For every $s\in\bits$ and $h\in\cH_2$ with
$(A,B_0,B_1)=(h(a),h(z_0),h(z_1))$,
\begin{align}
 R_{Q_{s,s}}(h)&=2\alpha+\alpha(1-A)+4\alpha B_{1-s},
 &R^*_{Q_{s,s}}(\cH_2)&=2\alpha,\label{eq:equal-switch}\\
 R_{Q_{s,1-s}}(h)&=2\alpha+\alpha(1-A)+2\alpha(B_0+B_1),
 &R^*_{Q_{s,1-s}}(\cH_2)&=3\alpha.\label{eq:unequal-switch}
\end{align}
Therefore, for all $s,t\in\bits$ and $h\in\cH_2$,
\begin{equation}
 R_{Q_{s,t}}(h)-R^*_{Q_{s,t}}(\cH_2)
 \ge\alpha\ind{h(a)\ne Z(s,t)}.
 \label{eq:switch-penalty}
\end{equation}
\end{lemma}
\nopagebreak[4]\noindent\emph{Proof.} See \Cref{app:midpoint-proof}.

\subsection{The Paired Midpoint Family}
We now replicate the midpoint switch on disjoint coordinate pairs.
For every integer $D\ge2$, let
\begin{equation}
 q=\lfloor D/2\rfloor,\qquad
 U=[q]\times\bits,\qquad n=|U|=2q.
 \label{eq:qD}
\end{equation}
Thus there are $q$ coordinate pairs with pair $e\in[q]$ consisting of
terminals $(e,0)$ and $(e,1)$.
For each $e\in[q]$, let
\[
 z_{e,0}=e_{2e-1},\qquad z_{e,1}=e_{2e},
\]
where $e_1,\ldots,e_D$ are the standard basis vectors of $\R^D$,
and let $a_e=(z_{e,0}+z_{e,1})/2$.
For $u=(e,b)\in U$, let the feature marginal $\mu_u$ satisfy
\begin{equation}
 \mu_u(0)=\zeta,\qquad
 \mu_u(a_e)=\alpha,\qquad
 \mu_u(z_{e,i})=\rho\quad(i\in\bits),
 \label{eq:local-marginals}
\end{equation}
with zero mass elsewhere.
Let $\mu_D=(\mu_u)_{u\in U}$. Then the mixture marginal
$\bar\mu_D=\frac1n\sum_{u\in U}\mu_u$ satisfies
\begin{equation}
 \bar\mu_D(0)=\zeta,\qquad
 \bar\mu_D(a_e)=\alpha/q,\qquad
 \bar\mu_D(z_{e,i})=\rho/q.
 \label{eq:global-marginal}
\end{equation}

The conditional label probabilities at each terminal $u\in U$ are
determined by a bit $\sigma_u\in\bits$, as follows.
\begin{definition}[Paired midpoint family]\label{def:midpoint-family}
For $\sigma\in\bits^U$, let terminal $u=(e,b)\in U$ use the conditional
label probabilities in \eqref{eq:switch-labels}, with $s=\sigma_u$, for terminal pair $e$.
Let $P_u^\sigma$ denote the resulting local distribution, and let
$\mathbf P^\sigma=(P_u^\sigma)_{u\in U}$ and $P^\sigma=\frac{1}{n}\sum_uP_u^\sigma$.
Define the paired midpoint family by
$\mathcal M_D=\{\mathbf P^\sigma:\sigma\in\bits^U\}$.
For $e\in[q]$, let $Z_e(\sigma)=\ind{\sigma_{(e,0)}=\sigma_{(e,1)}}$,
and $Z(\sigma)=(Z_e(\sigma))_{e\in[q]}$.
\end{definition}

Every $\mathbf P^\sigma$ has feature marginals $\mu_D$, and hence
$\mathcal M_D\subseteq\cE(\mu_D)$. Moreover, for each terminal $u=(e,b)$,
$\sigma_u=i$ if and only if $z_{e,i}$ has conditional label probability $1/2$.

\begin{samepage}
\begin{lemma}[Pairwise decomposition and halfspace realizability]\label{lem:product-realization}
Let $Q^{(e)}$ denote the midpoint switch for terminal pair $e$. Then
\begin{equation}
 P^\sigma=\frac1q\sum_{e\in[q]}Q^{(e)}_{\sigma_{(e,0)},\sigma_{(e,1)}}.
 \label{eq:edge-mixture}
\end{equation}
For every terminal pair $e\in[q]$ and every $h\in\cH_D$,
$\bigl(h(a_e),h(z_{e,0}),h(z_{e,1})\bigr)\in\cP$.
Conversely, for any choice of patterns $p_e\in\cP$, $e\in[q]$,
there exists a single halfspace $h\in\cH_D$ realizing $p_e$ on every
terminal pair $e$.
Consequently, for every $\sigma\in\bits^U$, there exists a halfspace
$h\in\cH_D$ that simultaneously attains the optimal halfspace risk on
every terminal pair.
\end{lemma}
\noindent\emph{Proof.} See \Cref{app:product-proof}.

\end{samepage}

The next theorem follows from \Cref{lem:product-realization} by averaging
the midpoint-switch risks across all terminal pairs.

\begin{theorem}[Risk--distortion reduction]\label{thm:risk-distortion}
For every $\sigma\in\bits^U$,
\begin{equation}
 R^*_{P^\sigma}(\cH_D)=2\alpha+
 \frac\alpha q|\{e:Z_e(\sigma)=0\}|\le3\alpha=\frac3{64}.
 \label{eq:hard-optimum}
\end{equation}
Let $d_H$ denote the Hamming distance on $\bits^q$.
Then every $h\in\cH_D$ satisfies
\begin{equation}
 R_{P^\sigma}(h)-R^*_{P^\sigma}(\cH_D)
 \ge\frac\alpha q d_H\bigl((h(a_e))_e,Z(\sigma)\bigr).
 \label{eq:compiler-deterministic}
\end{equation}
\end{theorem}
\begin{proof}
For every $e\in[q]$, \Cref{lem:switch-risks} gives optimal halfspace risk
$2\alpha$ when $Z_e(\sigma)=1$ and $3\alpha$ when $Z_e(\sigma)=0$.
By \Cref{lem:product-realization}, there exists a halfspace in
$\cH_D$ that simultaneously attains these pairwise optimal risks for all
$e\in[q]$. Combining this with \eqref{eq:edge-mixture} gives
\eqref{eq:hard-optimum}.

For any $h\in\cH_D$, \Cref{lem:switch-risks} also gives excess risk at
least $\alpha$ on each terminal pair $e\in[q]$ for which
$h(a_e)\ne Z_e(\sigma)$. Applying \eqref{eq:edge-mixture} and summing over
these pairs gives \eqref{eq:compiler-deterministic}.
\end{proof}

\subsection{An Improper Learner}
The construction above makes the optimal proper prediction at each midpoint
depend on $Z_e(\sigma)$. We now show that, on $\mathcal M_D$, an
improper classifier can avoid this dependence entirely. For $x\in\R^D$, let
\[
 x_{e,i}=\langle x,z_{e,i}\rangle\qquad(e\in[q],\ i\in\bits).
\]
For $i\in\bits$, define
\begin{equation}
 h^{(i)}(x)=\ind{\sum_{e\in[q]}(2x_{e,i}-x_{e,1-i})>0},\qquad
 c_D(x)=h^{(0)}(x)\wedge h^{(1)}(x).
 \label{eq:conjunction}
\end{equation}
The classifier $c_D$ depends only on the marginal tuple $\mu_D$
and is independent of $\sigma$. It predicts one at every midpoint and
zero at every endpoint and at the origin.
The following proposition gives the risk of $c_D$ on $\mathcal M_D$.

\begin{proposition}[Zero-communication improper learner]\label{thm:improper}
For every $\mathbf P^\sigma\in\mathcal M_D$,
\begin{equation}
 R_{P^\sigma}(c_D)=2\alpha=\frac1{32}
 \le R^*_{P^\sigma}(\cH_D).
 \label{eq:improper-risk}
\end{equation}
In particular, the root can output $c_D$ with zero communication.
\end{proposition}
\begin{proof}
For every $e\in[q]$, $(h^{(0)},h^{(1)})$ takes values $(1,0)$ at
$z_{e,0}$, $(0,1)$ at $z_{e,1}$, $(1,1)$ at $a_e$, and $(0,0)$ at the
origin. Hence $c_D$ predicts the pattern $100$ on every terminal pair.
The midpoint and origin contribute zero to the risk.

The endpoint error is $\rho/2=2\alpha$ if $Z_e(\sigma)=1$ and
$2\rho(1/4)=\rho/2=2\alpha$ if $Z_e(\sigma)=0$.
Therefore every terminal pair contributes risk
$2\alpha$, and \eqref{eq:edge-mixture} gives $R_{P^\sigma}(c_D)=2\alpha$.
Then by \eqref{eq:hard-optimum}, $R^*_{P^\sigma}(\cH_D)\ge2\alpha$, proving
\eqref{eq:improper-risk}.
\end{proof}

\section{The Communication Lower Bound}
\label{sec:rooted-transport}

We now prove the proper-learning communication lower bound.
\Cref{thm:risk-distortion} shows that a successful proper learner must recover
most of the equality bits from its midpoint predictions. We convert this
recovery requirement into an information lower bound across spatial cuts
and then integrate these bounds over distance from the root.

Fix a unit-separated $p$-dimensional substrate $G$ and a legal protocol $\Pi$.
By \cref{lem:exact-kernel}, we may give
each terminal its exact conditional label probabilities.
Draw the terminal bits $(\sigma_u)_{u\in U}$ independently and uniformly.
For each $e\in[q]$, with $u=(e,0)$ and $v=(e,1)$, let
$Z_e=\ind{\sigma_u=\sigma_v}$ and
$\widehat Z_e=\widehat h(a_e)$, where $\widehat h$ is the root's output.
Let $Z=(Z_e)_{e\in[q]}$ and $\widehat Z=(\widehat Z_e)_{e\in[q]}$.

Consider a Euclidean ball centered at the root. After revealing the bits
held by terminals inside the ball, the equality bits associated with pairs
having at least one terminal outside remain independent and uniform,
regardless of whether one or both terminals in a pair lie outside the ball.
We use Fano's inequality~\cite{HoVerdu2010,ChenGuntuboyinaZhang2016} to
lower-bound the information required for their approximate recovery.

\begin{samepage}
\begin{lemma}[Information lower bound for approximate recovery]
\label{lem:success-sensitive-fano}
For an integer $k\ge1$, suppose $\Psi\in\bits^k$ is conditionally uniform given $S$,
and let $\widehat\Psi$ be a function of $(S,T)$. If
$\Pr[d_H(\Psi,\widehat\Psi)\le r]\ge\gamma$, where $r$ is an integer with
$0\le r\le k/2$ and $\gamma\in(0,1]$, then
\[
 I(\Psi;T\mid S)\ge\gamma k(1-\hbin(r/k))-1.
\]
\end{lemma}
\noindent\emph{Proof.} See \Cref{app:fano-proof}.
\end{samepage}

\begin{samepage}
To convert the information lower bound into a bit-meter lower bound, let
$d(v)=\|\phi(v)-\phi(r_\star)\|_2$
denote the distance from $v$ to the root, and for $t\ge0$ define
$\mathcal W_t=\{v\in\mathcal V:d(v)\le t\}$.
For $\mathcal W\subseteq\mathcal V$, recall that $C_{\mathcal W}$ denotes the expected
traffic across the edge boundary of $\mathcal W$.
We use cut-based communication accounting~\cite{Tiwari1987,ChattopadhyayRadhakrishnanRudra2014}
and integrate the resulting cut traffic over $t$,
following~\cite{Grover2015,BlakeKschischang2019}.

\end{samepage}

\begin{lemma}[Packing and radial integration]
\label{lem:ball-packing}\label{lem:radial-traffic}
For $t\ge0$, a radius-$t$ ball contains at most $(2t+1)^p$ points of a
unit-separated set in $\R^p$. Moreover, for every protocol,
\[
 \int_0^\infty C_{\mathcal W_t}\,dt
 =\sum_{xy\in E_G}\mathbb E|T_{xy}|\,|d(x)-d(y)|
 \le\BM_G(\Pi).
\]
\end{lemma}
\begin{proof}
Let $m$ be the number of points of the unit-separated set contained in a
radius-$t$ ball. The open radius-$1/2$ balls centered at these $m$ points
are pairwise disjoint and contained in the concentric radius-$(t+1/2)$
ball. Since the volume of a radius-$r$ ball in $\R^p$ is proportional to
$r^p$, $m(1/2)^p\le(t+1/2)^p$, and hence $m\le(2t+1)^p$.

For every edge $xy\in E_G$, $xy\in\partial_G\mathcal W_t$ if and only if
$\min\{d(x),d(y)\}\le t<\max\{d(x),d(y)\}$.
Consequently,
$\int_0^\infty\ind{xy\in\partial_G\mathcal W_t}\,dt=|d(x)-d(y)|$.
Since $E_G$ is finite, the definition of $C_{\mathcal W_t}$ gives
\begin{align*}
 \int_0^\infty C_{\mathcal W_t}\,dt
 &=\sum_{xy\in E_G}\mathbb E|T_{xy}|
   \int_0^\infty\ind{xy\in\partial_G\mathcal W_t}\,dt\\
 &=\sum_{xy\in E_G}\mathbb E|T_{xy}|\,|d(x)-d(y)|.
\end{align*}
By the reverse triangle inequality and \Cref{def:substrate},
$|d(x)-d(y)|\le\|\phi(x)-\phi(y)\|_2\le\ell_{xy}$.
Summing over $xy\in E_G$ gives
$\int_0^\infty C_{\mathcal W_t}\,dt\le\BM_G(\Pi)$.
\end{proof}

\begin{theorem}[Proper-learning lower bound]\label{thm:rooted-lower}
Let $a_0=1-\hbin(1/4)>0$ and
$q\ge\max\{2^p,6/a_0\}$.
For $0<\eps\le\alpha/8$, every proper learner that uses a legal
protocol $\Pi$ and achieves excess risk at most $\eps$ with probability at
least $2/3$ for every $\mathbf P^\sigma\in\mathcal M_D$ satisfies
\begin{equation}
 \sup_\sigma\BM_G(\Pi;\mathbf P^\sigma)
 \ge\frac{a_0}{24}q^{1+1/p}
 \label{eq:rooted-learning-lower}
\end{equation}
on every unit-separated $p$-dimensional substrate. The same bound holds
in the exact-kernel model.
\end{theorem}
\begin{proof}
By \Cref{lem:exact-kernel}, it suffices to prove the bound in the exact-kernel
model.
The assumed risk guarantee and \eqref{eq:compiler-deterministic} imply
$\Pr[d_H(Z,\widehat Z)\le q\eps/\alpha]\ge2/3$.
Let $r=\lfloor q/8\rfloor$. Since $d_H$ is integer-valued and
$\eps\le\alpha/8$, $\Pr[d_H(Z,\widehat Z)\le r]\ge2/3$.

Let $0<t\le q^{1/p}/4$, and define
$A_t=\{u\in U:\iota(u)\in\mathcal W_t\}$,
$J_t=\{e\in[q]:\{(e,0),(e,1)\}\not\subseteq A_t\}$, and $k=|J_t|$.
By \Cref{lem:ball-packing} and $q\ge2^p$,
$|A_t|\le(2t+1)^p\le q$.
Every terminal outside $A_t$ belongs to a pair in $J_t$,
hence $2k\ge2q-|A_t|\ge q$.

Let $S_t=(\sigma_{A_t},R)$. The terminal bits
$(\sigma_u)_{u\notin A_t}$ are independent and uniform given $S_t$.
We know that $Z_{J_t}$ is uniform given $S_t$ because each terminal pair in
$J_t$ contains at least one such terminal and distinct pairs use disjoint
sets of terminal bits.
In the exact-kernel model, the inputs in $\mathcal W_t$ are determined by
$\sigma_{A_t}$.
Since $r_\star\in\mathcal W_t$, cut replay and local evaluability imply that
$\widehat Z_{J_t}$ is a function of $(S_t,T_{\partial\mathcal W_t})$.
Since $d_H(Z_{J_t},\widehat Z_{J_t})\le d_H(Z,\widehat Z)$, we have
$\Pr[d_H(Z_{J_t},\widehat Z_{J_t})\le r]\ge2/3$.
Moreover, $k\ge q/2$ implies $r/k\le1/4$.
Thus, by Lemmas~\ref{lem:success-sensitive-fano} and~\ref{lem:transcript-information}
and the monotonicity of $\hbin$ on $[0,1/2]$,
\[
 C_{\mathcal W_t}
 \ge I(Z_{J_t};T_{\partial\mathcal W_t}\mid S_t)
 \ge\frac23 k a_0-1
 \ge\frac{a_0q}{3}-1\ge\frac{a_0q}{6},
\]
where the last inequality uses $q\ge6/a_0$.
Integrating over $0<t\le q^{1/p}/4$ and applying \Cref{lem:radial-traffic}
after averaging over $\sigma$ yields
\[
 \sup_\sigma\BM_G(\Pi;\mathbf P^\sigma)
 \ge\mathbb E_\sigma[\BM_G(\Pi;\mathbf P^\sigma)]
 \ge\int_0^{q^{1/p}/4}C_{\mathcal W_t}\,dt
 \ge\frac{a_0}{24}q^{1+1/p}.
\]
\end{proof}

Since $q=\lfloor D/2\rfloor=\Theta(D)$, this establishes the
$\Omega(D^{1+1/p})$ proper-learning lower bound.

\section{Upper Bound}
\label{sec:upper-improper}

We now give a matching $O(D^{1+1/p})$ upper bound for fixed $\eps$ over $\cE(\mu_D)$.
We place the terminals on an integer grid in $\R^p$ and connect each terminal
directly to the root.
Each terminal estimates the conditional label probabilities at its three
nonzero support points, quantizes each estimate to a finite set of levels,
and sends their binary encodings on a schedule known in advance to all terminals.
The root averages the two reported estimates
for each support point, selects a minimizing pattern from the six feasible patterns
for each terminal pair, and concatenates the corresponding coefficient vectors.

\begin{samepage}
\begin{theorem}[Proper-learning upper bound]\label{thm:grid-upper}
For every integer $p\ge1$ there is a constant $C_p>0$ such that, for every
integer $D\ge2$, $\eps\in(0,1/4)$, and $\delta\in(0,1)$, there exist a
$p$-dimensional substrate $G$ and a legal protocol $\Pi$ for a proper learner
such that, for every $\mathbf P\in\cE(\mu_D)$,
\[
 \Pr\!\left[R_P(\wh h)\le R_P^*(\cH_D)+\eps\right]\ge1-\delta
\]
and
\begin{equation}
 \BM_G(\Pi;\mathbf P)
 \le C_pD^{1+1/p}(1+\log(1/\eps)).
 \label{eq:grid-cost}
\end{equation}
In particular, the learner uses
\[
 O\!\left(\frac{\log(D/\delta)}{\eps^2}\right)
\]
samples per terminal.
\end{theorem}
\end{samepage}

\begin{proof}[Proof sketch]
With the terminals placed on a unit grid of side length $\lceil n^{1/p}\rceil$
and the root at one terminal, the total root-to-terminal distance is
$O(n^{1+1/p})$. Set
\[
 \tau=\min\{1/8,\eps/[4(\alpha+2\rho)]\}.
\]
Using $O(\frac{\log(D/\delta)}{\tau^2})$ samples per terminal, with probability
at least $1-\delta$, every reported conditional label probability is estimated
within $\tau$. The quantized estimates can each be encoded using
$O(1+\log(1/\eps))$ bits.

Each terminal pair has total nonzero mass $\alpha+2\rho$, and since the
Bernoulli prediction loss is $1$-Lipschitz in the conditional label probability,
it follows that each feasible pattern's risk is estimated within
$(\alpha+2\rho)\tau$. Minimizing the estimated risk therefore selects a pattern
with true risk at most $2(\alpha+2\rho)\tau$ above the minimum true risk for
that pair.
Since the population risk averages the contributions of the terminal pairs,
the same bound holds for the overall excess risk.
The chosen $\tau$ therefore gives
excess risk at most $\eps$.
Multiplying the per-terminal report length by the total root-to-terminal distance gives
\eqref{eq:grid-cost}.
The full proof is given in \Cref{app:upper-proof}.
\end{proof}

\section{Discussion and Open Questions}
\label{sec:open-questions}

We have established matching upper and lower bounds for agnostic halfspace
learning that depend explicitly on the dimension of physical space.
For each fixed physical dimension $p$, the feature marginals $\mu_D$
on $n=\Theta(D)$ terminals give optimal worst-case expected cost
$\Theta(D^{1+1/p})$ for both proper and improper learning over $\cE(\mu_D)$,
for sufficiently small fixed $\eps>0$ and arbitrarily high confidence.
The resulting costs are $\Theta(D^{3/2})$ in two dimensions and
$\Theta(D^{4/3})$ in three dimensions.
These bounds hold after optimizing the terminal placement, communication
network, and output location, and the lower bounds remain valid when each
terminal knows its exact conditional label probabilities.
Thus physical dimension affects the asymptotic communication cost even when
local statistical estimation has been removed from the learning problem.
The $\Theta(n^{1+1/p})$ rate here relies on the feature dimension growing
with the number of terminals. For fixed $D,\eps,\delta$,
\Cref{app:fixed-dimension-proof} gives a proper-learning upper bound
$O(n^{1/p})$.

For the growing-dimensional setting of our main results, allowing
three-dimensional rather than planar placement improves the optimal bit-meter
scaling by a factor of $D^{1/6}$. An important direction for future work is to
understand how much of this theoretical advantage can be realized in
three-dimensional architectures, where physical placement, interconnect
routing, and thermal constraints must also be considered.

The restricted family $\mathcal M_D$ shows that requiring the output to be
proper can impose the entire $\Theta(D^{1+1/p})$ communication cost.
Each local conditional label distribution is determined by one terminal bit,
and the midpoint predictions of a halfspace with sufficiently small excess
risk agree with most of the equality bits associated with the terminal pairs.
An improper learner that outputs a fixed conjunction of two halfspaces
satisfies the same risk guarantee
without acquiring this information and therefore requires no communication.
When conditional labels are allowed to vary over the full environment
$\cE(\mu_D)$, improper learning also requires $\Theta(D^{1+1/p})$ bit-meters.
Since the feature marginals are identical in these two settings, the comparison
shows how the permitted conditional label distributions and the required
form of the output affect the information that must reach the root.

The conjunction of two halfspaces also provides a starting point for studying other
output restrictions. For intersections of $k$ halfspaces, one can retain
the optimal risk over that class as the benchmark while allowing the learner
to output an intersection of $k+1$ halfspaces.
More generally, a characterization of spatial properness separations should
account for the prediction patterns permitted by the hypothesis class,
the local feature marginals, and the family of conditional label
distributions. Our midpoint construction derives its information requirement
from a pattern that no halfspace can realize.
The connection between proper distributed learning and realizability testing
in~\cite{KaneLivniMoranYehudayoff2019} suggests studying which other finite
prediction constraints can force information to cross spatial cuts under
an excess-risk guarantee.

In the realizable setting, knowledge of the mixture feature marginal allows
an improper predictor to be replaced by an approximately closest halfspace
under disagreement probability. The resulting halfspace has classification
error at most twice the original predictor's error plus an arbitrarily small
additive term~\cite{AsilisDevicDughmiSharanTeng2025}.
This replacement requires no further communication in our model.
In contrast, our proper--improper separation on $\mathcal M_D$ shows that marginal knowledge does not provide
an analogous removal of the communication cost of properness under the
additive excess-risk criterion.
An extension would allow the local feature distributions to vary and make
them accessible only through samples at their respective terminals, while
keeping a finite feature domain publicly known.
It would also be interesting to understand how limited knowledge of the
feature marginals affects the cost of properness in the realizable setting,
under Massart noise around a common target halfspace with corruption bounded
by a fixed $\beta<1/2$, and under arbitrary conditional labels.

Our upper bounds specify how many samples suffice for the proposed protocols.
A further question is how the minimum bit-meter cost depends on
$m,D,n,\eps$ when each terminal $u$ has at most $m$ independent labeled
examples from $P_u$, and whether proper and improper learners achieve
different tradeoffs.
In \Cref{thm:grid-upper}, the precision used to estimate and report conditional
label probabilities determines both the local sample requirement and the
$\log(1/\eps)$ factor in the communication bound.
The same labeled examples can also be used to estimate local risk differences
between candidate halfspaces.
A more specific question is whether a protocol based on these estimates can
reduce the logarithmic factor while retaining the sample bound and
excess-risk guarantee.

\label{page:main-end}

\appendix
\section{Proofs of Lemmas}
\label{app:lemmas}

\subsection{Proof of \texorpdfstring{\Cref{lem:exact-kernel}}{Lemma \ref*{lem:exact-kernel}}}\label{app:exact-kernel-proof}
\begin{proof}
We simulate the learner by generating its requested samples locally from the
feature marginals and exact conditional label probabilities.
Whenever terminal $u$ requests a sample, draw $X\sim\mu_u$ and then
$Y\mid X\sim\Bern(\eta_{u,X})$, using randomness independent
across requests and terminals and of the learner's original randomness.
The resulting pair $(X,Y)$ has distribution $P_u$.

To compare the original and simulated executions, consider the sample
sequences available at the terminals. In both models, terminal $u$ has an
i.i.d.\ sequence of samples from $P_u$, independent of the sequences at other
terminals and of the learner's randomness. The sample sequences and learner
randomness therefore have the same joint distribution in both models.
Running the same learner with these inputs gives the same joint distribution
of transcripts and outputs.

\begin{samepage}
The simulation uses only local randomness and preserves the learner's
communication procedure. Thus the simulated protocol remains legal, with
the same expected bit-meter cost. \qedhere\par
\end{samepage}
\end{proof}

\subsection{Proof of \texorpdfstring{\Cref{lem:switch-risks}}{Lemma \ref*{lem:switch-risks}}}\label{app:midpoint-proof}
\begin{proof}
We compute the risk and identify an optimal feasible pattern separately
for equal and unequal bits, then deduce the excess-risk bound in
\eqref{eq:switch-penalty}.
The origin has label zero and $h(0)=0$, so it contributes zero to the risk.
The midpoint contributes $\alpha(1-A)$.

For $s=t$, the endpoint $z_s$ has conditional label probability $1/2$
and contributes $\rho/2=2\alpha$, while $z_{1-s}$ contributes $\rho B_{1-s}$.
Summing these contributions gives the risk formula in \eqref{eq:equal-switch}.
The risk is therefore at least $2\alpha$, and the feasible pattern
$A=B_s=1$, $B_{1-s}=0$ attains this value.

For $s\ne t$, each endpoint has conditional label probability $1/4$,
so $z_i$ contributes $\rho(1/4+B_i/2)$ to the risk.
Summing the contributions gives the risk identity in \eqref{eq:unequal-switch}.
If $A=0$, the risk is at least $3\alpha$.
If $A=1$, \eqref{eq:radon-implication} gives $B_0+B_1\ge1$, so the risk
is at least $4\alpha$.
The feasible pattern $000$ attains $3\alpha$, establishing the optimal risk
in \eqref{eq:unequal-switch}.

To obtain \eqref{eq:switch-penalty}, we compare the risk of $h$ with the
optimum in each case. For $s=t$, \eqref{eq:equal-switch} gives excess risk at least
$\alpha(1-A)$. For $s\ne t$, subtracting $3\alpha$ in
\eqref{eq:unequal-switch} and applying \eqref{eq:radon-implication} gives excess risk
\[
 -\alpha A+2\alpha(B_0+B_1)\ge\alpha A.
\]
Together, these bounds establish \eqref{eq:switch-penalty}.
\end{proof}

\subsection{Proof of \texorpdfstring{\Cref{lem:product-realization}}{Lemma \ref*{lem:product-realization}}}\label{app:product-proof}
\begin{proof}
The two terminals in pair $e$ have total population weight $2/n=1/q$, and
their equal mixture is $Q^{(e)}_{\sigma_{(e,0)},\sigma_{(e,1)}}$.
Summing over $e\in[q]$ gives \eqref{eq:edge-mixture}.

For every terminal pair $e$, the predictions at $a_e,z_{e,0},z_{e,1}$
depend only on the two coefficients along $z_{e,0},z_{e,1}$, so their
pattern belongs to $\cP$. Conversely, given patterns $p_e\in\cP$ for
$e\in[q]$, choose a two-dimensional weight vector realizing each $p_e$.
Concatenating these vectors and setting any remaining coordinate to zero
gives a single halfspace realizing $p_e$ on every terminal pair.

For a fixed $\sigma$, choose a risk-minimizing pattern $p_e$ from the
finite set $\cP$ for each terminal pair $e$. The preceding construction yields
a halfspace attaining the optimal halfspace risk on every terminal pair.
\end{proof}

\subsection{Proof of \texorpdfstring{\Cref{lem:success-sensitive-fano}}{Lemma \ref*{lem:success-sensitive-fano}}}\label{app:fano-proof}
\begin{proof}
Since $\Psi$ is conditionally uniform given $S$, we have $H(\Psi\mid S)=k$.
By the conditional mutual information identity,
\[
 I(\Psi;T\mid S)
 =H(\Psi\mid S)-H(\Psi\mid S,T)
 =k-H(\Psi\mid S,T).
\]
Thus, it suffices to upper-bound $H(\Psi\mid S,T)$.

We first bound the size of a Hamming ball of radius $r$ in $\bits^k$:
\[
 B(k,r)=\sum_{j=0}^r\binom{k}{j}\le2^{k\hbin(r/k)}.
\]
For $r=0$, $B(k,0)=1$. For $r\ne0$, let $\lambda=r/k\in(0,1/2]$.
Under independent $\Bern(\lambda)$ coordinates, every vector of Hamming
weight $j\le r$ has probability
\[
 \lambda^j(1-\lambda)^{k-j}
 \ge\lambda^r(1-\lambda)^{k-r}
 =2^{-k\hbin(\lambda)}.
\]
There are $B(k,r)$ such vectors, and their total probability is at most one.
Thus $B(k,r)2^{-k\hbin(\lambda)}\le1$, which gives the bound.

We now apply this bound to the recovery event.
Let $J=\ind{d_H(\Psi,\widehat\Psi)\le r}$
and $\theta=\Pr[J=1]\ge\gamma$.
Since $\widehat\Psi$ is a function of $(S,T)$, conditioning on $(S,T)$
fixes the center of the Hamming ball. On $J=1$, $\Psi$ has at most
$B(k,r)$ possible values, while on $J=0$, it has at most $2^k$.
Hence, whenever the conditioning event has positive probability,
\[
 H(\Psi\mid S,T,J=1)\le\log B(k,r),
 \qquad H(\Psi\mid S,T,J=0)\le k.
\]

\begin{samepage}
Since $J$ is binary and determined by $(\Psi,S,T)$, the entropy chain rule gives
\[
 \begin{aligned}
 H(\Psi\mid S,T)
 &=H(J\mid S,T)+H(\Psi\mid S,T,J)\\
 &\le1+\theta\log B(k,r)+(1-\theta)k\\
 &\le k-\theta k\bigl(1-\hbin(r/k)\bigr)+1.
 \end{aligned}
\]
Substituting this bound into the mutual information identity and using
$\theta\ge\gamma$ yields
\[
 \begin{aligned}
 I(\Psi;T\mid S)
 &\ge\theta k\bigl(1-\hbin(r/k)\bigr)-1\\
 &\ge\gamma k\bigl(1-\hbin(r/k)\bigr)-1,
 \end{aligned}
\]
which proves the lemma. \qedhere\par
\end{samepage}
\end{proof}

\section{Proof of \texorpdfstring{\Cref{thm:grid-upper}}{Theorem \ref*{thm:grid-upper}}}\label{app:upper-proof}
We decompose the risk over terminal pairs, bound the effect of errors in the
conditional label probabilities, and construct quantized estimates with the
required accuracy.

\subsection{Risk Decomposition}\label{app:block-risk}
Fix $\mathbf P\in\cE(\mu_D)$. For $e\in[q]$,
$x\in\{a_e,z_{e,0},z_{e,1}\}$, and $u\in\{(e,0),(e,1)\}$, let
$\eta_{u,x}=P_u(Y=1\mid X=x)$.
By \eqref{eq:local-marginals}, the two terminals in pair $e$ assign equal
feature mass to $x$, while all other terminals assign zero.
Hence, under the population mixture $P$,
\begin{equation}
 \eta_{e,x}=\frac{\eta_{(e,0),x}+\eta_{(e,1),x}}2.
 \label{eq:edge-eta}
\end{equation}
For $b\in\bits$ and $t\in[0,1]$, define the Bernoulli prediction loss
$\ell(b,t)=t+b(1-2t)$. For $b=(A,B_0,B_1)\in\cP$, define
\begin{equation}
 R_e(b)=\alpha\ell(A,\eta_{e,a_e})+
 \rho\ell(B_0,\eta_{e,z_{e,0}})+\rho\ell(B_1,\eta_{e,z_{e,1}}).
 \label{eq:block-risk}
\end{equation}
Every $h\in\cH_D$ satisfies $h(0)=0$, so the origin contributes
$C_0(P)=\zeta P(Y=1\mid X=0)$ to $R_P(h)$.

\begin{lemma}[Risk decomposition and minimization]\label{lem:block-decomposition}
For $h\in\cH_D$ and $e\in[q]$, define
$b_e(h)=(h(a_e),h(z_{e,0}),h(z_{e,1}))$. Then
\begin{align}
 R_P(h)&=C_0(P)+\frac{1}{q}\sum_{e\in[q]}R_e(b_e(h)),\label{eq:block-decomp}\\
 R_P^*(\cH_D)&=C_0(P)+\frac{1}{q}\sum_{e\in[q]}\min_{b\in\cP}R_e(b).
 \label{eq:block-optimum}
\end{align}
\end{lemma}
\begin{proof}
The mixture feature masses in \eqref{eq:global-marginal} give
\eqref{eq:block-decomp}.
For every $h\in\cH_D$, the prediction pattern $b_e(h)$ belongs to $\cP$
for every $e\in[q]$. Thus \eqref{eq:block-decomp} gives
\[
 R_P^*(\cH_D)\ge C_0(P)+\frac{1}{q}\sum_{e\in[q]}\min_{b\in\cP}R_e(b).
\]
Since $\cP$ is finite, choose a minimizing pattern for each terminal pair.
By \Cref{lem:product-realization}, there exists a halfspace realizing all
these patterns and attaining the preceding bound, proving
\eqref{eq:block-optimum}.
\end{proof}

\subsection{Stability of Risk Minimization}\label{app:block-stability}
\begin{lemma}[Stability of risk minimization]\label{lem:plugin}
Let $\tau>0$. Suppose the estimates $\wt\eta_{e,x}\in[0,1]$ satisfy
$|\wt\eta_{e,x}-\eta_{e,x}|\le\tau$ for every $e\in[q]$ and
$x\in\{a_e,z_{e,0},z_{e,1}\}$.
Define $\wt R_e$ by replacing each $\eta_{e,x}$ with $\wt\eta_{e,x}$
in \eqref{eq:block-risk}. For each $e\in[q]$, choose a pattern $\wh b_e$
minimizing $\wt R_e$ over $\cP$.
These patterns are simultaneously realizable by a halfspace, and every
halfspace $\wh h\in\cH_D$ realizing them satisfies
\[
 R_P(\wh h)-R_P^*(\cH_D)\le2(\alpha+2\rho)\tau.
\]
\end{lemma}
\begin{proof}
Let $M_0=\alpha+2\rho$. Since $\ell(b,t)$ is $1$-Lipschitz in $t$,
we have $|\wt R_e(b)-R_e(b)|\le M_0\tau$ for every $e\in[q]$ and
$b\in\cP$. For each $e$, let $b_e^*$ minimize $R_e$ over $\cP$. Then
\[
 R_e(\wh b_e)\le\wt R_e(\wh b_e)+M_0\tau
 \le\wt R_e(b_e^*)+M_0\tau\le R_e(b_e^*)+2M_0\tau.
\]
By \Cref{lem:product-realization}, a single halfspace realizes all selected
patterns. Averaging the preceding inequality over the terminal pairs and
applying \Cref{lem:block-decomposition} gives the claimed excess-risk bound
for every such halfspace.
\end{proof}

\subsection{Local Estimation}\label{app:local-estimation}
\Cref{lem:local-estimation} constructs quantized estimates of the local
conditional label probabilities from a fixed number of samples per terminal.

\begin{lemma}[Local estimation]\label{lem:local-estimation}
For $K\ge1$ and $\tau,\delta\in(0,1)$, suppose at most $K$ conditional
label probabilities $\eta_{u,x}$ must be reported, with
$\mu_u(\{x\})\ge m_*>0$ for each required pair $(u,x)$. Let
\begin{equation}
 L_0=\ln(4K/\delta),\qquad
 M=\left\lceil\frac{2L_0}{\tau^2}\right\rceil,\qquad
 N=\left\lceil\frac{8(M+L_0)}{m_*}\right\rceil.
 \label{eq:sample-parameters}
\end{equation}
From $N$ samples per terminal, the required probabilities can be estimated
and reported so that, with probability at least $1-\delta$, every reported
estimate differs from its corresponding conditional label probability by
at most $\tau$. Each report uses
$\left\lceil\log_2(\lceil2/\tau\rceil+1)\right\rceil$ bits on every execution.
\end{lemma}

\begin{proof}
For a required pair $(u,x)$, let $C_{u,x}$ be the number of occurrences
of $x$ among the $N$ feature observations at terminal $u$, and let
$\lambda=N\mu_u(\{x\})$. Then $\lambda\ge Nm_*\ge8(M+L_0)$,
so $M\le\lambda/8$.
The multiplicative Chernoff bound~\cite{Chernoff1952} gives
\[
 \Pr[C_{u,x}<M]\le e^{-49\lambda/128}
 \le e^{-L_0}=\frac{\delta}{4K}.
\]

Let $J=\lceil2/\tau\rceil$. If $C_{u,x}<M$, report zero.
Otherwise, average the first $M$ labels observed at $x$ and round the
average to the nearest level in $\{j/J:0\le j\le J\}$.
Denote the reported estimate by $\wt\eta_{u,x}$.

Conditional on any realization of the feature observations with
$C_{u,x}\ge M$, the selected labels are independent $\Bern(\eta_{u,x})$
variables. By Hoeffding's inequality~\cite{Hoeffding1963}, the conditional
probability that their average differs from $\eta_{u,x}$ by more than
$\tau/2$ is at most
\[
 2e^{-M\tau^2/2}\le2e^{-L_0}=\frac{\delta}{2K}.
\]
Quantization changes the average by at most $1/(2J)\le\tau/4$.
Thus, whenever the unquantized average has error at most $\tau/2$, the
reported estimate has error at most $3\tau/4<\tau$.
Averaging over the feature observations gives
\[
 \Pr\!\left[C_{u,x}\ge M,\ |\wt\eta_{u,x}-\eta_{u,x}|>\tau\right]
 \le\frac{\delta}{2K}.
\]
Combining this with the bound on $\Pr[C_{u,x}<M]$, the failure probability
for each required estimate is at most $3\delta/(4K)$.
A union bound gives total failure probability at most $3\delta/4\le\delta$.

Every report identifies one of the $J+1$ quantization levels, including
when the reported value is zero. Encoding this choice uses
$\lceil\log_2(J+1)\rceil$ bits on every execution.
\end{proof}

\subsection{Proof of \texorpdfstring{\Cref{thm:grid-upper}}{Theorem \ref*{thm:grid-upper}}}\label{app:upper-completion}
\begin{proof}
Place the terminals at distinct points of
$\{0,\ldots,g-1\}^p$, where $g=\lceil n^{1/p}\rceil$, and put the root
at one terminal. Connect every other terminal to the root by a straight
link of Euclidean length.
The sum of link lengths is at most $\sqrt p\,ng=O(n^{1+1/p})$.
Set $K=3n$, $m_*=\alpha$, and
\[
 \tau=\min\{1/8,\eps/[4(\alpha+2\rho)]\}.
\]
Each terminal constructs three quantized estimates using the procedure in
\Cref{lem:local-estimation}. Each nonroot terminal sends its reports to
the root on a fixed schedule, while the root computes its own estimates
locally. For each nonzero support point $x$ of terminal pair $e$, the root
forms an estimate of the mixture conditional label probability,
\[
 \wt\eta_{e,x}=\frac{\wt\eta_{(e,0),x}+\wt\eta_{(e,1),x}}{2}.
\]
The root chooses a pattern minimizing $\wt R_e$ over $\cP$ for every
terminal pair $e$ and concatenates coefficient vectors realizing the
selected patterns, setting any remaining coordinate to zero.
By \Cref{lem:product-realization}, the resulting classifier $\wh h$
belongs to $\cH_D$, and the root can evaluate it using the constructed
coefficient vector without further communication.
The fixed sample count, report lengths, and communication schedule give
a legal protocol under \Cref{def:complete-transcript}.

By \Cref{lem:local-estimation}, with probability at least $1-\delta$,
every local estimate differs from its conditional label probability by
at most $\tau$. By \eqref{eq:edge-eta}, averaging the two estimates preserves
the error bound $\tau$ at every nonzero support point.
\Cref{lem:plugin} therefore gives
\[
 R_P(\wh h)-R_P^*(\cH_D)\le2(\alpha+2\rho)\tau\le\eps.
\]

Since $n=\Theta(D)$ and $\tau=\Theta(\eps)$, \Cref{lem:local-estimation}
gives $O(\log(D/\delta)/\eps^2)$ samples per terminal and
$O(1+\log(1/\eps))$ bits per report.
Each link carries three reports, and the sum of link lengths is
$O(n^{1+1/p})$. Hence
\[
 \BM_G(\Pi;\mathbf P)
 =O\!\left(D^{1+1/p}(1+\log(1/\eps))\right),
\]
uniformly over $\mathbf P\in\cE(\mu_D)$, proving \eqref{eq:grid-cost}.
\end{proof}

\section{Fixed Feature Dimension}
\label{app:fixed-dimension-proof}
We prove the upper bound for fixed feature dimension discussed in \Cref{sec:open-questions}.

\begin{proposition}[Fixed feature dimension]\label{prop:fixed-dimension}
For fixed positive integers $p,D$ and fixed $\eps,\delta\in(0,1)$,
for every marginal tuple $\mu$ on $n$ terminals,
\[
 \OptBM^{\rm prop}_{p}(\cH_D,\cE(\mu),\eps,\delta)
 =O(n^{1/p}).
\]
\end{proposition}
\begin{proof}
Let $\mu=(\mu_u)_{u\in U}$ be a marginal tuple on $n$ terminals,
let $\bar\mu=\frac1n\sum_{u\in U}\mu_u$, and set $\eta=\eps/3$.
For $h,g\in\cH_D$, define the disagreement probability
\[
 d_{\bar\mu}(h,g)=\Pr_{X\sim\bar\mu}[h(X)\ne g(X)].
\]
Since $\cH_D$ has VC dimension $D$, we apply Haussler's packing
bound~\cite{Haussler1995} to construct a finite $\eta$-cover.
For arbitrary $\bar\mu$, consider any finite family $F\subseteq\cH_D$
satisfying $d_{\bar\mu}(h,g)>\eta$ for all distinct $h,g\in F$.
Since $F$ is finite, a sufficiently large i.i.d.\ sample from $\bar\mu$
has, with positive probability, empirical disagreement greater than
$\eta/2$ for every such pair.
Applying Haussler's packing bound to the predictions on this sample gives
$|F|=O(\eta^{-D})$, independently of the sample size.
By this bound, there exists a finite maximal $\eta$-separated family
$H_0\subseteq\cH_D$ with $N=|H_0|=O(\eta^{-D})$.
By maximality, $H_0$ is an $\eta$-cover. In particular,
\[
 \min_{g\in H_0}d_{\bar\mu}(h,g)\le\eta
 \qquad\text{for every }h\in\cH_D.
\]
Fix $H_0=\{h_1,\ldots,h_N\}$ and its ordering as part of the protocol.
Let $P$ be the equal mixture of an arbitrary tuple in $\cE(\mu)$.
Since its feature marginal is $\bar\mu$, for every $h,g\in\cH_D$ we have
\[
 |R_P(h)-R_P(g)|\le d_{\bar\mu}(h,g).
\]
Since $H_0$ is an $\eta$-cover with $\eta=\eps/3$, taking the infimum
over $\cH_D$ gives
\[
 \min_{h\in H_0}R_P(h)
 \le R_P^*(\cH_D)+\frac{\eps}{3}.
\]

Place the terminals on a unit grid as in \Cref{sec:upper-improper},
put the root at one terminal, and connect every other terminal directly
to the root. Each link has length $O(n^{1/p})$.
Using shared randomness, select
\[
 m=\left\lceil\frac{9\ln(2N/\delta)}{2\eps^2}\right\rceil
\]
terminal indices independently and uniformly from $U$ before communication
begins. For each selected index $u$, terminal $u$ draws a fresh example
$(X,Y)\sim P_u$ and sends the $N$-bit vector
\[
 \bigl(\ind{h_i(X)\ne Y}\bigr)_{i=1}^{N}
\]
to the root. If the selected terminal is the root, it computes this vector
locally. The resulting examples are i.i.d.\ from $P$.
The root averages each coordinate over the $m$ examples and selects a
hypothesis $\wh h\in H_0$ of minimum empirical risk.

By Hoeffding's inequality~\cite{Hoeffding1963} and a union bound,
with probability at least $1-\delta$, every empirical risk differs from
its population risk by at most $\eps/3$.
Then, empirical risk minimization and the preceding bound give
\[
 R_P(\wh h)
 \le \min_{h\in H_0}R_P(h)+\frac{2\eps}{3}
 \le R_P^*(\cH_D)+\eps.
\]
Since $H_0\subseteq\cH_D$ is known at the root, the selected hypothesis
is proper and can be evaluated without further communication.

For each fixed realization of the shared randomness, the communication
schedule and message lengths are fixed, so the protocol is legal under
\Cref{def:complete-transcript}.
Each of the at most $m$ messages contains $N$ bits and travels a distance
$O(n^{1/p})$, giving bit-meter cost $O(mNn^{1/p})$.
Since the bounds on $m$ and $N$ depend only on $D,\eps,\delta$, the result
follows.
\end{proof}

\section{Improper Learning over the Full Environment}
\label{app:improper-full}

To establish the improper lower bound in \Cref{thm:full-environment}, we use
the feature marginals $\mu_D$ defined in \eqref{eq:local-marginals} and construct
a different family of conditional label distributions.

\subsection{Terminal Bits and Bayes Predictions}\label{app:private-labels}

For each $e\in[q]$, let $\sigma_e$ be an independent uniform bit held at
terminal $(e,0)$. For every $x\in\{a_e,z_{e,0},z_{e,1}\}$, let the conditional
label probabilities at terminals $(e,0)$ and $(e,1)$ be $\sigma_e$ and $1/2$,
respectively. Let the origin always have label zero. Together with the fixed
feature marginals, these probabilities define local distributions
$\widetilde P_u^\sigma$. Let
\[
 \widetilde{\mathbf P}^\sigma=(\widetilde P_u^\sigma)_{u\in U}\in\cE(\mu_D),
 \qquad
 \widetilde P^\sigma=\frac1n\sum_{u\in U}\widetilde P_u^\sigma.
\]

\begin{lemma}[Bayes predictions and excess risk]
\label{lem:improper-family-bayes}
\label{lem:improper-family-distortion}
Under $\widetilde P^\sigma$, every nonzero support point in terminal pair
$e\in[q]$ has conditional label probability $1/4+\sigma_e/2$.
The Bayes classifier predicts $\sigma_e$ at the three nonzero support points
of each terminal pair and zero at the origin. These predictions are realized
by a homogeneous halfspace.
Every measurable binary classifier $g$ satisfies
\begin{equation}
 R_{\widetilde P^\sigma}(g)-R^*_{\widetilde P^\sigma}(\cH_D)
 \ge\frac\rho{2q}\sum_{e\in[q]}\ind{g(z_{e,0})\ne\sigma_e}.
 \label{eq:improper-family-distortion}
\end{equation}
\end{lemma}
\begin{proof}
By \eqref{eq:edge-eta}, the conditional probability of label one at each
nonzero support point of terminal pair $e$ is
$(\sigma_e+1/2)/2=1/4+\sigma_e/2$.
The Bayes prediction at each such point is therefore $\sigma_e$.
Since the patterns $000$ and $111$ belong to $\cP$, the set of prediction
patterns realizable by a homogeneous halfspace, \Cref{lem:product-realization}
gives a halfspace realizing these predictions across all terminal pairs.
Thus the optimal halfspace risk equals the Bayes risk.

For any classifier $g$, a prediction at $z_{e,0}$ differing from $\sigma_e$
increases the conditional loss by
\[
 \left|2\left(\frac14+\frac{\sigma_e}{2}\right)-1\right|=\frac12.
\]
By \eqref{eq:global-marginal}, this point has population mass $\rho/q$.
Since the excess-risk contributions from all other support points are
nonnegative, summing over $e\in[q]$ gives \eqref{eq:improper-family-distortion}.
\end{proof}

\begin{samepage}
\subsection{Proof of the Improper Lower Bound in \texorpdfstring{\Cref{thm:full-environment}}{Theorem \ref*{thm:full-environment}}}
\label{app:improper-lower-proof}
We first establish a communication lower bound for recovering independent
terminal bits.

\begin{lemma}[Terminal-bit recovery]
\label{lem:private-label-transport}
Let $\sigma=(\sigma_i)_{i=1}^m$ be independent uniform bits held at
distinct terminals $u_1,\ldots,u_m$, with all other inputs fixed.
Suppose a legal protocol $\Pi$ produces root estimates
$\widehat\sigma\in\{0,1\}^m$ satisfying
\[
 \Pr[d_H(\sigma,\widehat\sigma)\le m/8]\ge2/3.
\]
Let $a_0=1-\hbin(1/4)>0$. For $m\ge\max\{2^{p+1},6/a_0\}$,
\[
 \BM_G(\Pi)\ge\frac{a_0}{24\cdot2^{1/p}}m^{1+1/p}.
\]
\end{lemma}
\end{samepage}
\begin{proof}
Let $t_0=(m/2)^{1/p}/4$. For $0<t\le t_0$, define
\[
 A_t=\{i\in[m]:\iota(u_i)\in\mathcal W_t\},
 \qquad k=m-|A_t|.
\]
By \Cref{lem:ball-packing} and $m\ge2^{p+1}$,
\[
 |A_t|\le(2t+1)^p\le m/2,
\]
so $k\ge m/2$.
Let $S_t=(\sigma_{A_t},R)$. Conditional on $S_t$, the bits
$\sigma_{[m]\setminus A_t}$ are independent and uniform.
Since all other inputs are fixed and the root belongs to $\mathcal W_t$,
cut replay implies that $\widehat\sigma_{[m]\setminus A_t}$ is a function
of $(S_t,T_{\partial\mathcal W_t})$.
Let $r=\lfloor m/8\rfloor$. Since
\[
 d_H\bigl(\sigma_{[m]\setminus A_t},\widehat\sigma_{[m]\setminus A_t}\bigr)
 \le d_H(\sigma,\widehat\sigma),
\]
the assumed recovery guarantee implies
\[
 \Pr\left[
 d_H\bigl(\sigma_{[m]\setminus A_t},\widehat\sigma_{[m]\setminus A_t}\bigr)
 \le r\right]\ge\frac23.
\]
Since $r/k\le1/4$, Lemmas~\ref{lem:success-sensitive-fano}
and~\ref{lem:transcript-information} and the monotonicity of $\hbin$ on
$[0,1/2]$ give
\[
 \begin{aligned}
 C_{\mathcal W_t}
 &\ge I\bigl(\sigma_{[m]\setminus A_t};
 T_{\partial\mathcal W_t}\mid S_t\bigr)\\
 &\ge\frac23ka_0-1\ge\frac{a_0m}{6},
 \end{aligned}
\]
where the last inequality uses $m\ge6/a_0$.
Integrating over $0<t\le t_0$ and applying \Cref{lem:radial-traffic} yields
\[
 \begin{aligned}
 \BM_G(\Pi)
 &\ge\int_0^{t_0}C_{\mathcal W_t}\,dt\\
 &\ge\frac{a_0m}{6}\cdot\frac{(m/2)^{1/p}}4\\
 &=\frac{a_0}{24\cdot2^{1/p}}m^{1+1/p}.
 \end{aligned}
\]
\end{proof}

\begin{proof}[Proof of the lower bound in \eqref{eq:full-environment-improper}]
By \Cref{lem:exact-kernel}, it suffices to prove the bound in the exact-kernel
model. Let $g$ be the classifier output at the root, and define
$\widehat\sigma_e=g(z_{e,0})$ for every $e\in[q]$.
Suppose $g$ has excess risk at most $\eps$. By \Cref{lem:improper-family-distortion},
\[
 d_H(\sigma,\widehat\sigma)
 \le\frac{2q\eps}{\rho}
 =\frac{q\eps}{2\alpha}
 \le\frac q{16}.
\]
Since the learner satisfies the risk guarantee for every
$\widetilde{\mathbf P}^\sigma\in\cE(\mu_D)$, averaging over uniform $\sigma$ yields
\[
 \Pr[d_H(\sigma,\widehat\sigma)\le q/8]\ge1-\delta\ge\frac23.
\]
In the exact-kernel model, the input at terminal $(e,0)$ is determined by
$\sigma_e$, while the inputs at terminals $(e,1)$ are fixed.
Applying \Cref{lem:private-label-transport} with $m=q$ therefore gives,
for sufficiently large $D$,
\[
 \begin{aligned}
 \sup_{\mathbf P\in\cE(\mu_D)}\BM_G(\Pi;\mathbf P)
 &\ge\mathbb E_\sigma\left[\BM_G(\Pi;\widetilde{\mathbf P}^\sigma)\right]\\
 &\ge\frac{a_0}{24\cdot2^{1/p}}q^{1+1/p}.
 \end{aligned}
\]
Since $q=\Theta(D)$, we obtain the $\Omega(D^{1+1/p})$ improper-learning lower bound
in \eqref{eq:full-environment-improper}.
\end{proof}

\section{Proofs of the Main Theorems}
\label{sec:conclusion}

\begin{proof}[Proof of \cref{thm:main}]
Let $\eps_*=\alpha/8$. Since $1-\delta\ge2/3$, \Cref{thm:rooted-lower}
implies that, for every
$0<\eps\le\eps_*$ and all sufficiently large $D$ depending on $p$, the
worst-case expected bit-meter communication cost of proper learning on
$\mathcal M_D$ is at least $(a_0/24)q^{1+1/p}$, even in the exact-kernel
model. Taking the infimum and using $q=\lfloor D/2\rfloor=\Theta(D)$ gives the
$\Omega(D^{1+1/p})$ lower bound in \eqref{eq:main-law}.

For the matching upper bound, we use the grid placement from the proof of
\Cref{thm:grid-upper} and construct a protocol that recovers the terminal
bits directly, with communication cost independent of $\eps$ and $\delta$.
At terminal $u=(e,b)$, the conditional label probability is $1/2$ at
$z_{e,\sigma_u}$ and zero at the other endpoint, by
\eqref{eq:switch-labels}. Since each endpoint has feature mass $\rho$,
an example with label one at an endpoint occurs with probability $\rho/2$
and identifies $\sigma_u$.

Take $N=\lceil(2/\rho)\ln(n/\delta)\rceil$ samples per terminal.
Each terminal reports the bit identified by a positively labeled endpoint,
or zero if no such example is observed. Each nonroot terminal sends its
one-bit report to the root on a fixed schedule, while the root computes
its own report locally. For every $\sigma$, an incorrect report requires
that no positively labeled endpoint occurs among the $N$ samples.
Therefore, by a union bound, the probability that at least one report is
incorrect is at most
\[
 n(1-\rho/2)^N\le ne^{-N\rho/2}\le\delta.
\]
With probability at least $1-\delta$, the root recovers all terminal bits
correctly, and by \Cref{lem:switch-risks} it can choose a risk-minimizing
prediction pattern for each terminal pair. By \Cref{lem:product-realization},
there exists a halfspace in $\cH_D$ that attains the optimal halfspace risk,
constructed by concatenating coefficient vectors realizing these patterns.
Since each nonroot terminal transmits one bit and the sum of link lengths
in the grid placement is $O(n^{1+1/p})$, the bit-meter cost is
$O(D^{1+1/p})$, independently~of~$\eps$~and~$\delta$.

For improper learning, \Cref{thm:improper} and \eqref{eq:hard-optimum} give
\[
 R_{P^\sigma}(c_D)=2\alpha=\frac1{32}
 \le R_{P^\sigma}^*(\cH_D)
 \le3\alpha=\frac3{64}
\]
for every $\sigma$. Since $c_D$ depends only on the feature marginals,
the root can output it without communication. Thus we establish the
improper-learning claim for every $\eps,\delta\in(0,1)$.
\end{proof}

\begin{proof}[Proof of \cref{thm:full-environment}]
\label{proof:full-environment}
Since $\mathcal M_D\subseteq\cE(\mu_D)$, the lower bound for proper learning
in \eqref{eq:full-environment-proper} follows from \Cref{thm:main}.
For the proper-learning upper bound, \Cref{thm:grid-upper}
gives a learner with worst-case expected bit-meter cost $O(D^{1+1/p})$
over $\cE(\mu_D)$, for every fixed $0<\eps\le\eps_*$. The same learner
is admissible for improper learning, giving the improper-learning upper
bound in \eqref{eq:full-environment-improper}. Finally, the improper-learning
lower bound in \eqref{eq:full-environment-improper} follows from
\Cref{app:improper-full}.
\end{proof}

\section{Further Related Work}
\label{sec:related-work}

We extend the discussion in Section~\ref{sec:prior-work} to additional results
on geometric computation, network communication, and learning under resource
constraints. Classical VLSI lower bounds relate information transfer to
geometric restrictions on circuit layouts~\cite{Thompson1979,AhoUllmanYannakakis1983}.
For binary multiplication, \cite{AbelsonAndreae1980,BrentKung1981} exploit the
fact that multiplication by a power of two shifts the bits of the other
operand, deriving area--time lower bounds from the resulting information
transfer. Yao~\cite{Yao1981Entropic} develops an entropy-based approach to
VLSI lower bounds, extending information-transfer arguments to single-output
computations and average computation time. Other physical models incorporate
constraints on information propagation. Chazelle and
Monier~\cite{ChazelleMonier1985} consider propagation delays proportional to
wire length in an analysis of circuit area, time, and period, whereas Bilardi
and Preparata~\cite{BilardiPreparata1995} study parallel-machine scalability
under finite propagation speed and minimum component size.
Vit\'anyi~\cite{Vitanyi1988} derives lower bounds on installed interconnect
length in spatially embedded graphs. For a binary hypercube on $n$ vertices,
these bounds imply total interconnect length $\Omega(n^{1+1/p})$ in fixed
physical dimension $p$. Unlike the bit-meter measure used here, this bound
concerns the network connections themselves rather than the traffic they
carry. More recently, \cite{GianinazziEtAl2025} study total Manhattan message
distance on a two-dimensional dataflow grid, obtaining matching energy bounds
of $\Theta(n)$ for parallel scans and randomized rank selection and
$\Theta(n^{3/2})$ for sorting. Their sorting lower bound follows from the
distance required to move items according to a permutation, whereas our lower
bound derives from the information needed to satisfy a statistical risk
guarantee.

The communication required to compute a function on a network can also
depend on the computation performed at intermediate vertices. For a $k$-link
linear array whose two endpoints hold the inputs, forwarding a two-party
protocol incurs at most $k$ times its two-party communication cost.
\cite{KushilevitzLinialOstrovsky1996} show that
this upper bound is not always a lower bound, whereas
\cite{Dietzfelbinger1997} establishes a lower bound up to a universal constant
factor, including results for public-coin randomized protocols. Multiparty communication
lower bounds have also been obtained through symmetrization, which
\cite{PhillipsVerbinZhang2012} use to reduce certain $k$-party problems to
distributional two-party communication problems, including coordinate-wise
XOR. For set disjointness,
\cite{BravermanEllenOshmanPitassiVaikuntanathan2013} develop information-cost
bounds that account for what both a coordinator and the individual players
learn from their exchanges. In our setting, the complete classifier must be
evaluable at a single root, so the lower bound only requires information that
can be recovered there. Xu and Raginsky~\cite{XuRaginsky2017} study approximate
function computation on networks, bounding the necessary information across
cuts and using channel-capacity and contraction arguments to derive
computation-time lower bounds. We bound information across each cut
by expected transcript length and integrate these bounds over spatial
distance to obtain bit-meter costs.

Communication constraints have also been studied in wireless sensor
networks, where the function to be computed influences the attainable rate
under interference constraints~\cite{GiridharKumar2005}. For $n$ sensors
placed uniformly at random in the plane, each holding one input bit,
\cite{DuttaKanoriaManjunathRadhakrishnan2008} prove, with high probability over
their placement, that computing the parity of these bits with constant error
requires $\Omega(n\log\log n)$ noisy local broadcast transmissions when
transmission power is near the connectivity threshold.
Related statistical problems impose different energy and communication
objectives. Nowak and Mitra~\cite{NowakMitra2003} study the tradeoff between
estimation accuracy and communication energy in hierarchical boundary
estimation, while \cite{LiBakshiGrover2016} use bit-meter costs to analyze
sparse support recovery in compressed sensing. Mahzoon, Li, Li, and
Grover~\cite{MahzoonLiLiGrover2016} study supervised learning and classification
from Gaussian class-conditional observations, with different sensors
measuring different feature coordinates. They allocate quantization rates
across sensors under energy models that scale linearly or exponentially
with the number of bits. In our setting, each terminal instead receives
independent labeled examples from its own distribution, and we study the
bit-meter cost of achieving an excess-risk guarantee relative to the
optimal halfspace over their mixture.

The computational complexity of agnostic learning of halfspaces provides a
separate restriction. Under uniform feature marginals on the Boolean cube
or unit sphere, and log-concave feature marginals,
\cite{KalaiKlivansMansourServedio2008} obtain improper learners using $L_1$
polynomial regression, whereas
\cite{FeldmanGopalanKhotPonnuswami2006,GuruswamiRaghavendra2009} establish
hardness results for finding high-agreement halfspaces under unrestricted
marginals. For standard Gaussian marginals,
\cite{DiakonikolasKaneKontonisTzamosZarifis2021} give a proper agnostic learner
with running time polynomial in the feature dimension for fixed excess
risk. Subsequent work establishes conditional computational lower bounds,
including for improper agnostic learning under Gaussian
marginals~\cite{DiakonikolasKaneRen2023,Tiegel2023}. Our model leaves
computation uncharged and studies the communication required for learning.
In our construction, an optimal halfspace can be determined directly from
the local conditional label probabilities, yet proper learning still
requires $\Omega(D^{1+1/p})$~bit-meters.

The combinatorial structure of hypothesis classes also influences the
sample complexity of proper learning. Bousquet, Hanneke, Moran, and
Zhivotovskiy~\cite{BousquetHannekeMoranZhivotovskiy2020} relate proper PAC
learnability to Helly-type parameters, including the hollow star number.
Our midpoint construction similarly exploits a labeling that no homogeneous
halfspace can realize, but uses this restriction to establish a
distance-weighted communication lower bound rather than a sample-complexity
bound. Collaborative PAC learning~\cite{BlumHaghtalabProcacciaQiao2017} studies
the sample complexity of attaining small error on every client distribution.
Our setting treats the terminals as sources of data for a common
classification problem, evaluating the learned classifier under the equal
mixture of their local distributions rather than requiring separate
guarantees for each terminal.

\bibliographystyle{alpha}
\bibliography{references}

@article{AbelsonAndreae1980,
  author = {Harold Abelson and Peter Andreae},
  title = {\href{https://doi.org/10.1145/358808.358814}{Information transfer and area-time tradeoffs for {VLSI} multiplication}},
  journal = {Communications of the ACM},
  volume = {23},
  number = {1},
  pages = {20--23},
  year = {1980},
  doi = {10.1145/358808.358814},
}

@inproceedings{DiakonikolasKaneRen2023,
  author = {Ilias Diakonikolas and Daniel M. Kane and Lisheng Ren},
  title = {\href{https://proceedings.mlr.press/v202/diakonikolas23b.html}{Near-optimal cryptographic hardness of agnostically learning halfspaces and {ReLU} regression under {Gaussian} marginals}},
  booktitle = {Proceedings of the 40th International Conference on Machine Learning},
  series = {Proceedings of Machine Learning Research},
  volume = {202},
  pages = {7922--7938},
  year = {2023},
  url = {https://proceedings.mlr.press/v202/diakonikolas23b.html},
}

@inproceedings{Tiegel2023,
  author = {Stefan Tiegel},
  title = {\href{https://proceedings.mlr.press/v195/tiegel23a.html}{Hardness of agnostically learning halfspaces from worst-case lattice problems}},
  booktitle = {Proceedings of the 36th Conference on Learning Theory},
  series = {Proceedings of Machine Learning Research},
  volume = {195},
  pages = {3029--3064},
  year = {2023},
  url = {https://proceedings.mlr.press/v195/tiegel23a.html},
}

@article{Shannon1948,
  author = {Claude E. Shannon},
  title = {\href{https://doi.org/10.1002/j.1538-7305.1948.tb01338.x}{A mathematical theory of communication}},
  journal = {Bell System Technical Journal},
  volume = {27},
  pages = {379--423, 623--656},
  year = {1948},
  doi = {10.1002/j.1538-7305.1948.tb01338.x},
}

@article{Chernoff1952,
  author = {Herman Chernoff},
  title = {\href{https://doi.org/10.1214/aoms/1177729330}{A measure of asymptotic efficiency for tests of a hypothesis based on the sum of observations}},
  journal = {Annals of Mathematical Statistics},
  volume = {23},
  number = {4},
  pages = {493--507},
  year = {1952},
  doi = {10.1214/aoms/1177729330},
}

@article{Hoeffding1963,
  author = {Wassily Hoeffding},
  title = {\href{https://doi.org/10.1080/01621459.1963.10500830}{Probability inequalities for sums of bounded random variables}},
  journal = {Journal of the American Statistical Association},
  volume = {58},
  number = {301},
  pages = {13--30},
  year = {1963},
  doi = {10.1080/01621459.1963.10500830},
}

@inproceedings{DaumePhillipsSahaVenkatasubramanian2012,
  author = {Hal {Daum{\'e} III} and Jeff M. Phillips and Avishek Saha and Suresh Venkatasubramanian},
  title = {\href{https://proceedings.mlr.press/v22/daume12.html}{Protocols for learning classifiers on distributed data}},
  booktitle = {Proceedings of the 15th International Conference on Artificial Intelligence and Statistics},
  series = {Proceedings of Machine Learning Research},
  volume = {22},
  pages = {282--290},
  year = {2012},
  url = {https://proceedings.mlr.press/v22/daume12.html},
}

@article{BlakeKschischang2019,
  author = {Christopher G. Blake and Frank R. Kschischang},
  title = {\href{https://doi.org/10.1109/TIT.2018.2865701}{Energy, latency, and reliability tradeoffs in coding circuits}},
  journal = {IEEE Transactions on Information Theory},
  volume = {65},
  number = {2},
  pages = {935--946},
  year = {2019},
  doi = {10.1109/TIT.2018.2865701},
}

@article{Vitanyi1988,
  author = {Paul M. B. Vit{\'a}nyi},
  title = {\href{https://doi.org/10.1137/0217042}{Locality, communication, and interconnect length in multicomputers}},
  journal = {SIAM Journal on Computing},
  volume = {17},
  number = {4},
  pages = {659--672},
  year = {1988},
  doi = {10.1137/0217042},
}

@inproceedings{LiBakshiGrover2016,
  author = {Tongxin Li and Mayank Bakshi and Pulkit Grover},
  title = {\href{https://doi.org/10.1109/SPAWC.2016.7536775}{Fundamental limits and achievable strategies for low energy compressed sensing with applications in wireless communication}},
  booktitle = {Proceedings of the 17th IEEE International Workshop on Signal Processing Advances in Wireless Communications},
  pages = {1--6},
  year = {2016},
  doi = {10.1109/SPAWC.2016.7536775},
}

@article{MahzoonLiLiGrover2016,
  author = {Majid Mahzoon and Christy Li and Xin Li and Pulkit Grover},
  title = {\href{https://doi.org/10.1109/JSAC.2016.2545381}{Energy-constrained distributed learning and classification by exploiting relative relevance of sensors' data}},
  journal = {IEEE Journal on Selected Areas in Communications},
  volume = {34},
  number = {5},
  pages = {1417--1430},
  year = {2016},
  doi = {10.1109/JSAC.2016.2545381},
}

@article{GuruswamiRaghavendra2009,
  author = {Venkatesan Guruswami and Prasad Raghavendra},
  title = {\href{https://doi.org/10.1137/070685798}{Hardness of learning halfspaces with noise}},
  journal = {SIAM Journal on Computing},
  volume = {39},
  number = {2},
  pages = {742--765},
  year = {2009},
  doi = {10.1137/070685798},
}

@article{McMillan1956,
  author = {Brockway McMillan},
  title = {\href{https://doi.org/10.1109/TIT.1956.1056818}{Two inequalities implied by unique decipherability}},
  journal = {IRE Transactions on Information Theory},
  volume = {2},
  number = {4},
  pages = {115--116},
  year = {1956},
  doi = {10.1109/TIT.1956.1056818},
}

@article{HoVerdu2010,
  author = {Siu-Wai Ho and Sergio Verd{\'u}},
  title = {\href{https://doi.org/10.1109/TIT.2010.2080891}{On the interplay between conditional entropy and error probability}},
  journal = {IEEE Transactions on Information Theory},
  volume = {56},
  number = {12},
  pages = {5930--5942},
  year = {2010},
  doi = {10.1109/TIT.2010.2080891},
}

@inproceedings{AhoUllmanYannakakis1983,
  author    = {Alfred V. Aho and Jeffrey D. Ullman and Mihalis Yannakakis},
  title     = {\href{https://doi.org/10.1145/800061.808742}{On notions of information transfer in {VLSI} circuits}},
  booktitle = {Proceedings of the 15th Annual ACM Symposium on Theory of Computing},
  pages     = {133--139},
  year      = {1983},
  doi = {10.1145/800061.808742},
}

@inproceedings{BalcanBlumFineMansour2012,
  author    = {Maria-Florina Balcan and Avrim Blum and Shai Fine and Yishay Mansour},
  title     = {\href{https://proceedings.mlr.press/v23/balcan12a.html}{Distributed learning, communication complexity and privacy}},
  booktitle = {Proceedings of the 25th Annual Conference on Learning Theory},
  series    = {Proceedings of Machine Learning Research},
  volume    = {23},
  pages     = {26.1--26.22},
  year      = {2012},
  url = {https://proceedings.mlr.press/v23/balcan12a.html},
}

@inproceedings{BravermanGargMaNguyenWoodruff2016,
  author    = {Mark Braverman and Ankit Garg and Tengyu Ma and Huy L. Nguyen and David P. Woodruff},
  title     = {\href{https://doi.org/10.1145/2897518.2897582}{Communication lower bounds for statistical estimation problems via a distributed data processing inequality}},
  booktitle = {Proceedings of the 48th Annual ACM Symposium on Theory of Computing},
  pages     = {1011--1020},
  year      = {2016},
  doi = {10.1145/2897518.2897582},
}

@inproceedings{BravermanKolMoranSaxena2021,
  author    = {Mark Braverman and Gillat Kol and Shay Moran and Raghuvansh R. Saxena},
  title     = {\href{https://proceedings.mlr.press/v134/braverman21a.html}{Near optimal distributed learning of halfspaces with two parties}},
  booktitle = {Proceedings of the 34th Conference on Learning Theory},
  series    = {Proceedings of Machine Learning Research},
  volume    = {134},
  pages     = {724--758},
  year      = {2021},
  url = {https://proceedings.mlr.press/v134/braverman21a.html},
}

@inproceedings{ChattopadhyayRadhakrishnanRudra2014,
  author    = {Arkadev Chattopadhyay and Jaikumar Radhakrishnan and Atri Rudra},
  title     = {\href{https://doi.org/10.1109/FOCS.2014.73}{Topology matters in communication}},
  booktitle = {Proceedings of the 55th Annual IEEE Symposium on Foundations of Computer Science},
  pages     = {631--640},
  year      = {2014},
  doi = {10.1109/FOCS.2014.73},
}

@article{ChazelleMonier1985,
  author  = {Bernard Chazelle and Louis Monier},
  title   = {\href{https://doi.org/10.1145/3828.3834}{A model of computation for {VLSI} with related complexity results}},
  journal = {Journal of the ACM},
  volume  = {32},
  number  = {3},
  pages   = {573--588},
  year    = {1985},
  doi = {10.1145/3828.3834},
}

@inproceedings{DiakonikolasKaneKontonisTzamosZarifis2021,
  author    = {Ilias Diakonikolas and Daniel M. Kane and Vasilis Kontonis and Christos Tzamos and Nikos Zarifis},
  title     = {\href{https://proceedings.mlr.press/v134/diakonikolas21b.html}{Agnostic proper learning of halfspaces under {Gaussian} marginals}},
  booktitle = {Proceedings of the 34th Conference on Learning Theory},
  series    = {Proceedings of Machine Learning Research},
  volume    = {134},
  pages     = {1522--1551},
  year      = {2021},
  url = {https://proceedings.mlr.press/v134/diakonikolas21b.html},
}

@article{GuptaKumar2000,
  author = {Piyush Gupta and P. R. Kumar},
  title = {\href{https://doi.org/10.1109/18.825799}{The capacity of wireless networks}},
  journal = {IEEE Transactions on Information Theory},
  volume = {46},
  number = {2},
  pages = {388--404},
  year = {2000},
  doi = {10.1109/18.825799},
}

@article{Grover2015,
  author  = {Pulkit Grover},
  title   = {\href{https://doi.org/10.1109/TIT.2014.2365777}{Information friction and its implications on minimum energy required for communication}},
  journal = {IEEE Transactions on Information Theory},
  volume  = {61},
  number  = {2},
  pages   = {895--907},
  year    = {2015},
  doi = {10.1109/TIT.2014.2365777},
}

@article{KalaiKlivansMansourServedio2008,
  author  = {Adam Tauman Kalai and Adam R. Klivans and Yishay Mansour and Rocco A. Servedio},
  title   = {\href{https://doi.org/10.1137/060649057}{Agnostically learning halfspaces}},
  journal = {SIAM Journal on Computing},
  volume  = {37},
  number  = {6},
  pages   = {1777--1805},
  year    = {2008},
  doi = {10.1137/060649057},
}

@inproceedings{KaneLivniMoranYehudayoff2019,
  author    = {Daniel Kane and Roi Livni and Shay Moran and Amir Yehudayoff},
  title     = {\href{https://proceedings.mlr.press/v99/kane19a.html}{On communication complexity of classification problems}},
  booktitle = {Proceedings of the 32nd Conference on Learning Theory},
  series    = {Proceedings of Machine Learning Research},
  volume    = {99},
  pages     = {1903--1943},
  year      = {2019},
  url = {https://proceedings.mlr.press/v99/kane19a.html},
}

@article{KearnsSchapireSellie1994,
  author  = {Michael J. Kearns and Robert E. Schapire and Linda M. Sellie},
  title   = {\href{https://doi.org/10.1007/BF00993468}{Toward efficient agnostic learning}},
  journal = {Machine Learning},
  volume  = {17},
  number  = {2--3},
  pages   = {115--141},
  year    = {1994},
  doi = {10.1007/BF00993468},
}

@article{Radon1921,
  author  = {Johann Radon},
  title   = {\href{https://eudml.org/doc/158861}{{Mengen} konvexer {K{\"o}rper}, die einen gemeinsamen {Punkt} enthalten}},
  journal = {Mathematische Annalen},
  volume  = {83},
  pages   = {113--115},
  year    = {1921},
  url = {https://eudml.org/doc/158861},
}

@inproceedings{GianinazziEtAl2025,
  author = {Lukas Gianinazzi and Tal Ben-Nun and Maciej Besta and Saleh Ashkboos and Yves Baumann and Piotr Luczynski and Torsten Hoefler},
  title = {\href{https://doi.org/10.1109/IPDPS64566.2025.00021}{Energy-optimal and low-depth algorithmic primitives for spatial dataflow architectures}},
  booktitle = {Proceedings of the 39th IEEE International Parallel and Distributed Processing Symposium},
  pages = {142--153}, year = {2025}, publisher = {IEEE},
  doi = {10.1109/IPDPS64566.2025.00021},
}

@inproceedings{NowakMitra2003,
 author={Nowak, Robert and Mitra, Urbashi},
 title={\href{https://doi.org/10.1007/3-540-36978-3_6}{Boundary estimation in sensor networks: Theory and methods}},
 booktitle={Proceedings of the 2nd International Workshop on Information Processing in Sensor Networks (IPSN)},
 series={Lecture Notes in Computer Science}, volume={2634},
 pages={80--95}, year={2003}, publisher={Springer},
 doi={10.1007/3-540-36978-3_6},
}

@inproceedings{BousquetHannekeMoranZhivotovskiy2020,
  author = {Olivier Bousquet and Steve Hanneke and Shay Moran and Nikita Zhivotovskiy},
  title = {\href{https://proceedings.mlr.press/v125/bousquet20a.html}{Proper learning, {Helly} number, and an optimal {SVM} bound}},
  booktitle = {Proceedings of the 33rd Conference on Learning Theory},
  series = {Proceedings of Machine Learning Research},
  volume = {125}, pages = {582--609}, year = {2020}, publisher = {PMLR},
  url = {https://proceedings.mlr.press/v125/bousquet20a.html},
}

@inproceedings{Thompson1979,
  author    = {Clark D. Thompson},
  title     = {\href{https://doi.org/10.1145/800135.804401}{Area--time complexity for {VLSI}}},
  booktitle = {Proceedings of the 11th Annual ACM Symposium on Theory of Computing},
  pages     = {81--88},
  year      = {1979},
  doi = {10.1145/800135.804401},
}

@inproceedings{ZhangDuchiJordanWainwright2013,
  author    = {Yuchen Zhang and John C. Duchi and Michael I. Jordan and Martin J. Wainwright},
  title     = {\href{https://proceedings.neurips.cc/paper/2013/hash/d6ef5f7fa914c19931a55bb262ec879c-Abstract.html}{Information-theoretic lower bounds for distributed statistical estimation with communication constraints}},
  booktitle = {Advances in Neural Information Processing Systems 26},
  pages     = {2328--2336},
  year      = {2013},
  url = {https://proceedings.neurips.cc/paper/2013/hash/d6ef5f7fa914c19931a55bb262ec879c-Abstract.html},
}

@article{Haussler1995,
  author  = {David Haussler},
  title   = {\href{https://doi.org/10.1016/0097-3165(95)90052-7}{Sphere packing numbers for subsets of the {Boolean} $n$-cube with bounded {Vapnik--Chervonenkis} dimension}},
  journal = {Journal of Combinatorial Theory, Series A},
  volume  = {69},
  number  = {2},
  pages   = {217--232},
  year    = {1995},
  doi     = {10.1016/0097-3165(95)90052-7},
}

@article{BenedekItai1991,
  author = {Gyora M. Benedek and Alon Itai},
  title = {\href{https://doi.org/10.1016/0304-3975(91)90026-X}{Learnability with respect to fixed distributions}},
  journal = {Theoretical Computer Science},
  volume = {86}, number = {2}, pages = {377--389}, year = {1991},
  doi = {10.1016/0304-3975(91)90026-X},
}

@inproceedings{AsilisDevicDughmiSharanTeng2025,
  author = {Julian Asilis and Siddartha Devic and Shaddin Dughmi and Vatsal Sharan and Shang-Hua Teng},
  title = {\href{https://proceedings.mlr.press/v272/asilis25b.html}{Proper learnability and the role of unlabeled data}},
  booktitle = {Proceedings of the 36th International Conference on Algorithmic Learning Theory},
  series = {Proceedings of Machine Learning Research},
  volume = {272}, pages = {112--133}, year = {2025},
  url = {https://proceedings.mlr.press/v272/asilis25b.html},
}

@inproceedings{DaumePhillipsSahaVenkatasubramanian2012ALT,
  author = {Hal {Daum{\'e} III} and Jeff M. Phillips and Avishek Saha and Suresh Venkatasubramanian},
  title = {\href{https://doi.org/10.1007/978-3-642-34106-9_15}{Efficient protocols for distributed classification and optimization}},
  booktitle = {Proceedings of the 23rd International Conference on Algorithmic Learning Theory},
  series = {Lecture Notes in Computer Science},
  volume = {7568}, pages = {154--168}, year = {2012}, publisher = {Springer},
  doi = {10.1007/978-3-642-34106-9_15},
}

@article{PittValiant1988,
  author = {Leonard Pitt and Leslie G. Valiant},
  title = {\href{https://doi.org/10.1145/48014.63140}{Computational limitations on learning from examples}},
  journal = {Journal of the ACM},
  volume = {35}, number = {4}, pages = {965--984}, year = {1988},
  doi = {10.1145/48014.63140},
}

@inproceedings{MontasserHannekeSrebro2019,
  author = {Omar Montasser and Steve Hanneke and Nathan Srebro},
  title = {\href{https://proceedings.mlr.press/v99/montasser19a.html}{{VC} classes are adversarially robustly learnable, but only improperly}},
  booktitle = {Proceedings of the 32nd Conference on Learning Theory},
  series = {Proceedings of Machine Learning Research},
  volume = {99}, pages = {2512--2530}, year = {2019},
  url = {https://proceedings.mlr.press/v99/montasser19a.html},
}

@inproceedings{DanielyShalevShwartz2014,
  author = {Amit Daniely and Shai Shalev-Shwartz},
  title = {\href{https://proceedings.mlr.press/v35/daniely14b.html}{Optimal learners for multiclass problems}},
  booktitle = {Proceedings of the 27th Conference on Learning Theory},
  series = {Proceedings of Machine Learning Research},
  volume = {35}, pages = {287--316}, year = {2014},
  url = {https://proceedings.mlr.press/v35/daniely14b.html},
}

@inproceedings{GargMaNguyen2014,
  author = {Ankit Garg and Tengyu Ma and Huy L. Nguyen},
  title = {\href{https://papers.nips.cc/paper_files/paper/2014/hash/29883d52f2590df7dfb27c69493c91d8-Abstract.html}{On communication cost of distributed statistical estimation and dimensionality}},
  booktitle = {Advances in Neural Information Processing Systems 27},
  pages = {2726--2734}, year = {2014},
  url = {https://papers.nips.cc/paper_files/paper/2014/hash/29883d52f2590df7dfb27c69493c91d8-Abstract.html},
}

@inproceedings{FeldmanGopalanKhotPonnuswami2006,
  author = {Vitaly Feldman and Parikshit Gopalan and Subhash Khot and Ashok Kumar Ponnuswami},
  title = {\href{https://doi.org/10.1109/FOCS.2006.51}{New results for learning noisy parities and halfspaces}},
  booktitle = {Proceedings of the 47th Annual IEEE Symposium on Foundations of Computer Science},
  pages = {563--574}, year = {2006},
  doi = {10.1109/FOCS.2006.51},
}

@inproceedings{BlumHaghtalabProcacciaQiao2017,
  author = {Avrim Blum and Nika Haghtalab and Ariel D. Procaccia and Mingda Qiao},
  title = {\href{https://papers.nips.cc/paper_files/paper/2017/hash/186a157b2992e7daed3677ce8e9fe40f-Abstract.html}{Collaborative {PAC} learning}},
  booktitle = {Advances in Neural Information Processing Systems 30},
  pages = {2392--2401}, year = {2017},
  url = {https://papers.nips.cc/paper_files/paper/2017/hash/186a157b2992e7daed3677ce8e9fe40f-Abstract.html},
}

@article{ChenGuntuboyinaZhang2016,
  author = {Xi Chen and Adityanand Guntuboyina and Yuchen Zhang},
  title = {\href{https://jmlr.org/papers/v17/16-185.html}{On {Bayes} risk lower bounds}},
  journal = {Journal of Machine Learning Research},
  volume = {17}, number = {218}, pages = {1--58}, year = {2016},
  url = {https://jmlr.org/papers/v17/16-185.html},
}

@article{Tiwari1987,
  author = {Prasoon Tiwari},
  title = {\href{https://doi.org/10.1145/31846.32978}{Lower bounds on communication complexity in distributed computer networks}},
  journal = {Journal of the ACM},
  volume = {34},
  number = {4},
  pages = {921--938},
  year = {1987},
  doi = {10.1145/31846.32978},
}

@inproceedings{ChattopadhyayRudra2015,
  author = {Arkadev Chattopadhyay and Atri Rudra},
  title = {\href{https://doi.org/10.1007/978-3-662-47666-6_43}{The range of topological effects on communication}},
  booktitle = {Automata, Languages, and Programming (ICALP)},
  series = {Lecture Notes in Computer Science},
  volume = {9135},
  pages = {540--551},
  publisher = {Springer},
  year = {2015},
  doi = {10.1007/978-3-662-47666-6_43},
}

@inproceedings{KushilevitzLinialOstrovsky1996,
  author = {Eyal Kushilevitz and Nathan Linial and Rafail Ostrovsky},
  title = {\href{https://doi.org/10.1145/237814.237817}{The linear-array conjecture in communication complexity is false}},
  booktitle = {Proceedings of the Twenty-Eighth Annual ACM Symposium on Theory of Computing (STOC)},
  pages = {1--10},
  publisher = {ACM},
  year = {1996},
  doi = {10.1145/237814.237817},
}

@inproceedings{Dietzfelbinger1997,
  author = {Martin Dietzfelbinger},
  title = {\href{https://doi.org/10.1145/258533.258622}{The linear-array problem in communication complexity resolved}},
  booktitle = {Proceedings of the Twenty-Ninth Annual ACM Symposium on Theory of Computing (STOC)},
  pages = {373--382},
  publisher = {ACM},
  year = {1997},
  doi = {10.1145/258533.258622},
}

@inproceedings{PhillipsVerbinZhang2012,
  author = {Jeff M. Phillips and Elad Verbin and Qin Zhang},
  title = {\href{https://doi.org/10.1137/1.9781611973099.42}{Lower bounds for number-in-hand multiparty communication complexity, made easy}},
  booktitle = {Proceedings of the Twenty-Third Annual ACM-SIAM Symposium on Discrete Algorithms (SODA)},
  pages = {486--501},
  publisher = {SIAM},
  year = {2012},
  doi = {10.1137/1.9781611973099.42},
}

@inproceedings{BravermanEllenOshmanPitassiVaikuntanathan2013,
  author = {Mark Braverman and Faith Ellen and Rotem Oshman and Toniann Pitassi and Vinod Vaikuntanathan},
  title = {\href{https://doi.org/10.1109/FOCS.2013.77}{A tight bound for set disjointness in the message-passing model}},
  booktitle = {Proceedings of the 54th Annual IEEE Symposium on Foundations of Computer Science (FOCS)},
  pages = {668--677},
  publisher = {IEEE},
  year = {2013},
  doi = {10.1109/FOCS.2013.77},
}

@article{XuRaginsky2017,
  author = {Aolin Xu and Maxim Raginsky},
  title = {\href{https://doi.org/10.1109/TIT.2017.2664813}{Information-theoretic lower bounds for distributed function computation}},
  journal = {IEEE Transactions on Information Theory},
  volume = {63},
  number = {4},
  pages = {2314--2337},
  year = {2017},
  doi = {10.1109/TIT.2017.2664813},
}

@article{GiridharKumar2005,
  author = {Arvind Giridhar and P. R. Kumar},
  title = {\href{https://doi.org/10.1109/JSAC.2005.843543}{Computing and communicating functions over sensor networks}},
  journal = {IEEE Journal on Selected Areas in Communications},
  volume = {23},
  number = {4},
  pages = {755--764},
  year = {2005},
  doi = {10.1109/JSAC.2005.843543},
}

@inproceedings{DuttaKanoriaManjunathRadhakrishnan2008,
  author = {Chinmoy Dutta and Yashodhan Kanoria and D. Manjunath and Jaikumar Radhakrishnan},
  title = {\href{https://dl.acm.org/doi/10.5555/1347082.1347198}{A tight lower bound for parity in noisy communication networks}},
  booktitle = {Proceedings of the Nineteenth Annual ACM-SIAM Symposium on Discrete Algorithms (SODA)},
  pages = {1056--1065},
  publisher = {SIAM},
  year = {2008},
  doi = {10.5555/1347082.1347198},
}

@inproceedings{GroverGoldsmithSahai2012,
  author = {Pulkit Grover and Andrea Goldsmith and Anant Sahai},
  title = {\href{https://doi.org/10.1109/ISIT.2012.6284015}{Fundamental limits on the power consumption of encoding and decoding}},
  booktitle = {Proceedings of the IEEE International Symposium on Information Theory},
  pages = {2716--2720},
  year = {2012},
  doi = {10.1109/ISIT.2012.6284015},
}

@article{BlakeKschischang2015,
  author = {Christopher G. Blake and Frank R. Kschischang},
  title = {\href{https://doi.org/10.1109/TIT.2015.2421520}{Energy consumption of {VLSI} decoders}},
  journal = {IEEE Transactions on Information Theory},
  volume = {61},
  number = {6},
  pages = {3185--3198},
  year = {2015},
  doi = {10.1109/TIT.2015.2421520},
}

@inproceedings{VyavahareMahzoonGroverLimayeManjunath2014,
  author = {Pooja Vyavahare and Majid Mahzoon and Pulkit Grover and Nutan Limaye and D. Manjunath},
  title = {\href{https://doi.org/10.1109/ALLERTON.2014.7028441}{Information friction limits on computation}},
  booktitle = {Proceedings of the 52nd Annual Allerton Conference on Communication, Control, and Computing},
  pages = {93--100},
  year = {2014},
  doi = {10.1109/ALLERTON.2014.7028441},
}

@article{BrentKung1981,
  author = {Richard P. Brent and H. T. Kung},
  title = {\href{https://doi.org/10.1145/322261.322269}{The area-time complexity of binary multiplication}},
  journal = {Journal of the ACM},
  volume = {28},
  number = {3},
  pages = {521--534},
  year = {1981},
  doi = {10.1145/322261.322269},
}

@inproceedings{Yao1981Entropic,
  author = {Andrew C. Yao},
  title = {\href{https://doi.org/10.1145/800076.802483}{The entropic limitations on {VLSI} computations (Extended Abstract)}},
  booktitle = {Proceedings of the 13th Annual ACM Symposium on Theory of Computing},
  pages = {308--311},
  year = {1981},
  doi = {10.1145/800076.802483},
}

@article{BilardiPreparata1995,
  author = {Gianfranco Bilardi and Franco P. Preparata},
  title = {\href{https://doi.org/10.1006/jpdc.1995.1080}{Horizons of parallel computation}},
  journal = {Journal of Parallel and Distributed Computing},
  volume = {27},
  number = {2},
  pages = {172--182},
  year = {1995},
  doi = {10.1006/jpdc.1995.1080},
}

\end{document}